\documentclass[letterpaper]{article} %
\usepackage{aaai2027}  %
\usepackage[hyphens]{url}  %
\usepackage{graphicx} %
\usepackage{natbib}  %
\usepackage{caption} %
\usepackage{algorithm}
\usepackage{algpseudocode}

\usepackage{newfloat}
\usepackage{listings}
\DeclareCaptionStyle{ruled}{labelfont=normalfont,labelsep=colon,strut=off} %
\floatstyle{ruled}
\newfloat{listing}{tb}{lst}{}
\floatname{listing}{Listing}
\newif\iflong\longtrue
\usepackage[dvipsnames]{xcolor}
\usepackage{tikz}
\usepackage{dsfont}
\usepackage{pgfplots}
\usepgfplotslibrary{fillbetween}
\usetikzlibrary{patterns}
\usepackage{ltl}
\usepackage{todonotes}
\usepackage[inline]{enumitem}
\usepackage{subcaption}
\usepackage{stmaryrd}
\usepackage{listings}
\usepackage{multirow}
\usepackage[skins]{tcolorbox} %
\tcbset{highlight/.style={
  colback=cyan!8,          %
  colframe=cyan!60!black,  %
  boxrule=0pt,
  arc=0.5mm                 %
  left=1mm, right=1mm, top=2mm, bottom=2mm     %
}}

\usepackage{amsmath}
\usepackage{caption}
\usepackage{subcaption}

\allowdisplaybreaks

\usepackage[capitalize]{cleveref}

\usepackage{adjustbox}

\usetikzlibrary{arrows,backgrounds,decorations,decorations.pathmorphing,
	positioning,fit,automata,shapes,patterns,plotmarks,calc,trees}
\pgfplotsset{compat=1.18}

\usepackage{soul}

\usepackage{booktabs}
\usepackage{csquotes}

\usepackage{forest}

\usepackage{amsthm}

\newtheorem{theorem}{Theorem}
\newtheorem{lemma}{Lemma}
\newtheorem{definition}{Definition}

\newtheorem{rnexample}{Running Example}

\newcommand{\M}{\mathcal{M}}

\newcommand{\Dom}{\mathrm{Dom}}

\usepackage{enumitem}
\setdescription{noitemsep}

\tikzstyle{block} = [rectangle, draw,
    text width=2.5cm, text centered, rounded corners, minimum height=4em]
\tikzstyle{decision} = [diamond, draw,
    text width=1.5cm, text badly centered, inner sep=2pt]

\tikzset{every state/.style={inner sep=0pt, minimum size=15pt}}
\tikzset{MDP/.style={node distance=1.4cm, on grid, auto, initial text=,every label/.style={font=\footnotesize}},    action/.style={
            circle,
            fill=black,
                  draw=none,
                  minimum size=0pt,
                  inner sep=0.8pt,
                  outer sep=0pt,
    },
}

\usepackage{xspace}
\newcounter{goodsmileys}
\newcounter{badsmileys}
\newcommand{\Smiley}[2]{%
	\begin{tikzpicture}[-,scale=#2]
	\newcommand*{\SmileyRadius}{1.0}%
	\pgfmathsetmacro{\eyeX}{0.5*\SmileyRadius*cos(30)}
	\pgfmathsetmacro{\eyeY}{0.3*\SmileyRadius*sin(30)}
	\draw [line width=0.28mm] (\eyeX-0.25,\eyeY) -- (\eyeX-0.25,\eyeY+0.4);
	\draw [line width=0.28mm] (-\eyeX+0.25,\eyeY) -- (-\eyeX+0.25,\eyeY+0.4);

	\pgfmathsetmacro{\xScale}{2*\eyeX/180}
	\pgfmathsetmacro{\yScale}{1.0*\eyeY}
	\draw[line width=0.28mm, domain=-\eyeX:\eyeX]
	plot ({\x},{
		-0.1+#1*0.15 %
		-#1*1.75*\yScale*(sin((\x+\eyeX)/\xScale))-\eyeY});
	\end{tikzpicture}%
}%
\newcommand{\good}{%
  \stepcounter{goodsmileys}%
  \Smiley{0.6}{0.22}\xspace%
}
\newcommand{\bad}{%
  \stepcounter{badsmileys}%
  \Smiley{-0.6}{0.22}\xspace%
}

\usepackage{nicefrac}
\usepackage{mdframed}

\usepackage{fontawesome5}

\usepackage{graphicx}

\newsavebox{\iconXbox}
\newlength{\iconWidth}

\newcommand{\mathicon}[1]{\mathpalette\mathiconaux{#1}}

\newcommand{\mathiconaux}[2]{%
  \begingroup
  \sbox{\iconXbox}{$#1 X$}%
  \setlength{\iconWidth}{\wd\iconXbox}%
  \vcenter{\hbox{%
    \includegraphics[width=\iconWidth]{#2}%
  }}%
  \endgroup
}
\newcommand{\bike}{\mathicon{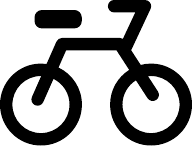}}
\newcommand{\bus}{\mathicon{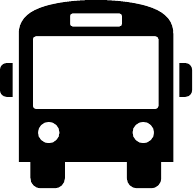}}
\newcommand{\rain}{\mathicon{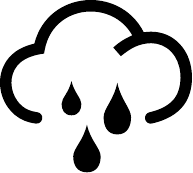}}
\newcommand{\cloudy}{\mathicon{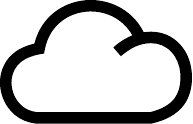}}
\newcommand{\sunny}{\mathicon{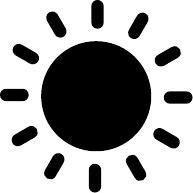}}

\mdfdefinestyle{MyFrame}{%
    linecolor=black,
    outerlinewidth=2pt,
    innertopmargin=4pt,
    innerbottommargin=4pt,
    innerrightmargin=6pt,
    innerleftmargin=6pt,
    leftmargin = 2pt,
    rightmargin = 2pt
}

\usepackage{mathtools}

\usepackage{pifont}

\usepackage{amsmath}

\renewcommand{\Pr}{\mathrm{Pr}}

\renewcommand{\P}{\mathbf{P}}

\newcommand{\Act}{\mathit{Act}}

\renewcommand{\notin}{\not\in}

\definecolor{vlightgray}{rgb}{0.9,0.9,0.9}
\definecolor{prettyred}{rgb}{1.0, 0.13, 0.32}
\definecolor{prettypink}{rgb}{0.98, 0.38, 0.5}
\definecolor{prettyblue}{rgb}{0.0, 0.30, 1.0}
 \definecolor{prettygreen}{rgb}{0.0, 0.5, 0.0}
\definecolor{prettygreen}{rgb}{0.01, 0.75, 0.24}

\makeatletter
\newlength{\customcommentwidth}

\newcommand{\customcomment}[2]{%
  \begingroup
  \if@twocolumn
    \if@firstcolumn
      \setlength{\customcommentwidth}{%
        \dimexpr 1in+\oddsidemargin-\marginparsep\relax
      }%
    \else
      \setlength{\customcommentwidth}{%
        \dimexpr \paperwidth-1in-\oddsidemargin-\textwidth-\marginparsep\relax
      }%
    \fi
  \else
    \setlength{\customcommentwidth}{\marginparwidth}%
  \fi

  \ifdim\customcommentwidth<0.1in
    \setlength{\customcommentwidth}{0.1in}%
  \fi

  \setlength{\marginparwidth}{\customcommentwidth}%
  \marginpar{%
    \hsize=\customcommentwidth
    \linewidth=\customcommentwidth
    \parindent=0pt
    \raggedright
    \scriptsize
    \color{#1}%
    \hyphenpenalty=0
    \exhyphenpenalty=0
    \emergencystretch=1em
    #2\par
  }%
  \endgroup
}
\makeatother

\makeatletter
\newcommand{\pushright}[1]{\ifmeasuring@#1\else\omit\hfill$\displaystyle{#1}$\fi\ignorespaces}
\newcommand{\pushleft}[1]{\ifmeasuring@#1\else\omit$\displaystyle{#1}$\hfill\fi\ignorespaces}
\makeatother

\newcommand{\Neigh}{\mathrm{Neigh}}
\newcommand{\D}{\mathcal{D}}
\renewcommand{\P}{\mathcal{P}}

\newcommand{\SCa}{\textbf{(SC1)}}
\newcommand{\SCb}{\textbf{(SC2)}}
\newcommand{\SCc}{\textbf{(SC3)}}

\newcommand{\ER}{\textrm{ER}}

\title{Actions Have Consequences: Policy Causality in MDPs}
\author{
    Linus Heck\equalcontrib\textsuperscript{\rm 1},
    Kenneth Rogale\equalcontrib\textsuperscript{\rm 2},
    Arshia Rafieioskouei\textsuperscript{\rm 2},
    Borzoo Bonakdarpour\textsuperscript{\rm 2},
    Sebastian Junges\textsuperscript{\rm 1}
}
\affiliations{
    \textsuperscript{\rm 1}Radboud University, Nijmegen, The Netherlands\\
    \textsuperscript{\rm 2}Michigan State University, East Lansing, Michigan, USA\\
    \{linus.heck, sebastian.junges\}@ru.nl,
    \{rogaleke, rafieios, borzoo\}@msu.edu
}

\nocopyright %

\begin{document}

\maketitle

\begin{abstract}
Markov decision processes (MDPs) are typically solved by computing a complete policy that assigns an action to every state.
We introduce policy causes: partial policies that fix actions only where necessary and sufficient to guarantee a specification, such as a reachability probability or expected reward threshold.
Policy causes are defined via a variant of Halpern-Pearl actual causality, giving a principled account of which decisions are jointly critical for satisfying a specification.
We show that finding a cardinality-minimal policy cause is NP-complete and provide two algorithms to compute one: a mixed-integer linear program that finds a globally smallest cause, and an anytime algorithm that samples satisfying policies and shrinks them via QuickXPlain, maintaining a running best guess.
Our experiments on diverse benchmarks from the literature, including models with millions of states, demonstrate two key messages: 
(1)~policy causes can provide concise explications of key decisions in these MDPs, and
(2)~policy causes can be efficiently computed using our novel algorithms. 
\end{abstract}

\section{Introduction}
Markov decision processes (MDPs) are the ubiquitous model for sequential decision-making under uncertainty.
Decision-making in MDPs is captured by policies, which map states to actions.
Computing a policy that meets a threshold on an expected reward or on a reachability probability is a well-understood problem, with solvers based on value iteration, policy iteration, or linear programming (LP) widely available.
However, these methods compute a single \emph{complete} policy that selects a concrete action in every state.
In this paper, we introduce \emph{policy causes}: \emph{partial} policies that fix actions in only a subset of the states, in a way that is both sufficient and necessary to satisfy a specification.

A partial policy represents a set of full policies, each consistent with the choices present in the partial policy.
Partial policies may have various downstream advantages, such as:
(1)~At design time, a partial policy gives designers the freedom to pick a full policy that takes additional preferences into account, e.g., regarding the cost of action execution, which may not be represented in the MDP.
(2)~At run time, the partial policy gives additional degrees of freedom to adapt an agent to secondary objectives, while ensuring it continues to meet the specification.
(3)~The reduced size of a partial policy may improve the validation and verification process of the policy, whether by humans or machines.

\begin{figure}
    \begin{subfigure}{0.4\linewidth}
    \centering
    \includegraphics[width=\linewidth]{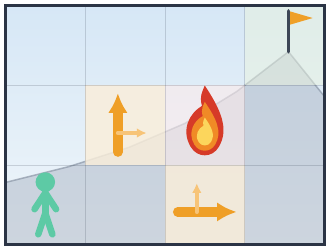}
    \caption{Climber Environment}
    \label{fig:climber}
    \end{subfigure}
    \begin{subfigure}{0.55\linewidth}
\begin{tikzpicture}[MDP]
                        \node[state, initial left, initial text={}] (s00) at (0,0) {$s_0$};
                        \node[state] (s10) at (0.9,0) {$s_1$};
                        \node[state] (s20) at (1.8,0) {$s_2$};
                        \node[state] (s30) at (2.7,0) {$s_3$};
                        \node[state] (s01) at (0,0.9) {$s_4$};
                        \node[state] (s11) at (0.9,0.9) {$s_5$};
                  \node[state] (h21) at (1.8,0.9) {$\bad$};
                        \node[state] (s31) at (2.7,0.9) {$s_6$};
                        \node[state] (s02) at (0,1.8) {$s_7$};
                        \node[state] (s12) at (0.9,1.8) {$s_8$};
                        \node[state] (s22) at (1.8,1.8) {$s_9$};
                        \node[state] (g32) at (2.7,1.8) {$\good$};
                        \node[action] (e00) at (0.45,0) {};
                        \node[action] (n00) at (0,0.45) {};
                        \node[action] (e10) at (1.35,0) {};
                        \node[action] (n10) at (0.9,0.45) {};
                        \node[action,fill=orange] (e20) at (2.25,0) {};
                        \node[action] (n20) at (1.8,0.45) {};
                        \node[action] (n30) at (2.7,0.45) {};
                        \node[action] (e01) at (0.45,0.9) {};
                        \node[action] (n01) at (0,1.35) {};
                        \node[action] (e11) at (1.35,0.9) {};
                        \node[action,fill=orange] (n11) at (0.9,1.35) {};
                        \node[action] (n31) at (2.7,1.35) {};
                        \node[action] (e02) at (0.45,1.8) {};
                        \node[action] (e12) at (1.35,1.8) {};
                        \node[action] (e22) at (2.25,1.8) {};
    \path[->] (s00) edge (e00) (s00) edge (n00);
    \path[->] (s10) edge (e10) (s10) edge (n10);
    \path[->,draw=orange] (s20) edge (e20);
    \path[->](s20) edge (n20);
    \path[->] (s30) edge (n30);
    \path[->] (s01) edge (e01) (s01) edge (n01);
    \path[->] (s11) edge (e11);
    \path[->,draw=orange] (s11) edge (n11);
    \path[->] (s31) edge (n31);
    \path[->] (s02) edge (e02);
    \path[->] (s12) edge (e12);
    \path[->] (s22) edge (e22);
    \path[->]
        (e00) edge (s10)
              edge[out=86,in=-24,looseness=1.18] (s01)
        (n00) edge (s01)
              edge[out=-4,in=156,looseness=1.18] (s10);
    \path[->]
        (e10) edge (s20)
              edge[out=86,in=-24,looseness=1.18] (s11)
        (n10) edge (s11)
              edge[out=-4,in=156,looseness=1.18] (s20);
    \path[->]
        (n20) edge (h21)
              edge[out=-4,in=156,looseness=1.18] (s30);
    \path[->,draw=orange]
        (e20) edge (s30)
              edge[out=86,in=-24,looseness=1.18] (h21);
    \path[->]
        (n30) edge (s31)
                    edge[bend left=34] (s30);
    \path[->]
        (e01) edge (s11)
              edge[out=86,in=-24,looseness=1.18] (s02)
        (n01) edge (s02)
              edge[out=-4,in=156,looseness=1.18] (s11);
    \path[->]
        (e11) edge (h21)
              edge[out=86,in=-24,looseness=1.18] (s12);
    \path[->,draw=orange]
        (n11) edge (s12)
              edge[out=-4,in=156,looseness=1.18] (h21);
    \path[->]
        (n31) edge (g32)
              edge[bend left=34] (s31);
    \path[->]
        (e02) edge (s12)
              edge[bend left=50] (s02)
        (e12) edge (s22)
              edge[bend left=50] (s12)
        (e22) edge (g32)
              edge[bend left=50] (s22);
      \path[->] (h21) edge[loop above, min distance=4.2mm] (h21);
    \path[->] (g32) edge[loop right, min distance=4.2mm] (g32);
\end{tikzpicture}
    \caption{Climber MDP}
    \label{fig:climbermdp}
    \end{subfigure}
    \caption{Climber Environment and MDP}
    \label{fig:climberboth}
\end{figure}
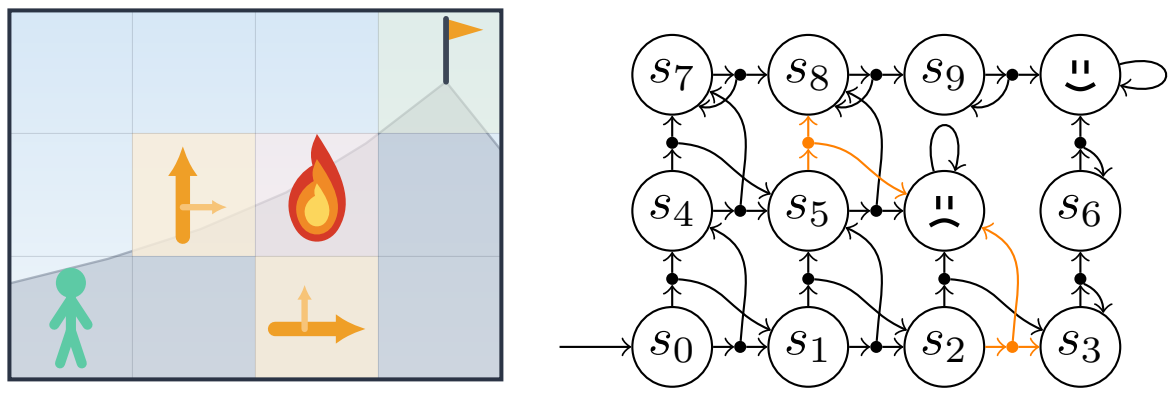

We first introduce policy causes intuitively.
Policy causes represent only the critical decisions, i.e., the decisions that are (jointly) sufficient and necessary to satisfy a specification: taking any strict subset will always lead to violation of the specification.
For example, consider the grid world depicted in \cref{fig:climberboth}.
At each cell, a climber chooses to move either up or right.
This succeeds with probability 0.8, but with probability 0.2, the climber slips in the other available direction.
Here, the two highlighted decisions form a policy cause, as they are sufficient and necessary for the climber to reach the goal with probability 0.8.
Knowing this cause tells us precisely where the guarantee comes from: the climber may choose freely at every other cell, e.g., to shorten the expected path, without ever risking the 0.8 success probability.

We formalize this notion of criticality by introducing \emph{policy causality}, in which a partial policy causes satisfaction of a specification in an MDP.
Our definition is inspired by actual causality~\cite{DBLP:conf/uai/HalpernP01} in general and feature causality in configurable systems~\cite{DBLP:journals/jss/DubslaffWBA24} in particular, both instances of the Halpern-Pearl (HP) framework for actual causality, which has been applied to domains ranging from robotics and cyber-physical systems~\cite{DBLP:journals/firai/ZibaeiB24,DBLP:journals/corr/abs-2502-09395,DBLP:conf/icaa2/LuRCSL23,DBLP:conf/acsos/ReydDD25a} to biology~\cite{Rafieioskouei2025,GUHA2025161134}.
We show that this connection is precise: policy causes correspond to actual causes in the standard structural-causal-model of HP causality.

In a broader context, policy causality can be seen as a new tool to \emph{diagnose MDPs} and the decisions that policies make, complementing existing approaches such as critical subsystems~\cite{DBLP:journals/tcs/WimmerJAKB14}, responsibility measures like Shapley values~\cite{DBLP:conf/aaai/Baier0M21}, and permissive policies~\cite{DBLP:journals/corr/DragerFK0U15}.
Unlike these, policy causes identify the \emph{joint} decisions essential to a specification, see also \cref{sec:related}.

We provide two ways to compute policy causes given an MDP and a specification.
As there are generally many policy causes in a given MDP, we prefer more concise causes.
First, we give a mixed integer LP (MILP) to compute a globally minimal policy cause.
As this is an NP-hard problem, we also provide an anytime algorithm that computes a running best guess of the smallest policy cause found yet.
We evaluate both algorithms on 24 benchmarks with up to millions of states.
Neither algorithm dominates: the MILP proves global minimality when it finishes, but its monolithic encoding can exhaust memory on the largest models, whereas the anytime algorithm trades this guarantee for robustness at scale.
On the lunar lander and loan-application benchmarks, the resulting causes are small enough to inspect directly, pinpointing the action changes that would repair a violated specification.

\noindent
\textbf{Contributions.}
In summary, we contribute the following.
(1)~We introduce policy causality, a variant of HP causality representing a necessary and sufficient set of critical decisions in an MDP.
(2)~As finding a cardinality-minimal cause is NP-hard, we give an MILP encoding that solves the problem exactly, together with an anytime algorithm that scales to larger models.
(3)~We evaluate both algorithms on 24 diverse benchmarks from the literature, showing their efficacy at scale, and we show on the lunar lander and loan-application benchmarks that the resulting causes are small enough to provide useful diagnostic information.

\section{Problem Statement}
We briefly recap MDPs and specifications before introducing policy causes.
A \emph{Markov decision process (MDP)} is a tuple \( \M = (S, s_I, Act, \mathcal{P}, R)\) with a finite set \(S\) of states, an initial state \( s_I \in S \), a finite set  \(Act\) of actions, a partial transition function \(\mathcal{P}\colon S \times Act \rightharpoonup Distr(S)\) and a reward function \(R \colon S \rightarrow \mathbb{R}_{\geq 0}\).
We write \(Act(s) := \{\alpha \in Act \mid \mathcal{P}(s, \alpha) \neq \bot\}\) for \emph{available actions} at \(s\).
A Markov chain (MC) is an MDP where \(|Act(s)|=1\) f.a.\ \(s \in S\).
A \emph{(deterministic) policy} is a function \(\pi\colon S \rightarrow Act\) s.t. \(\pi(s) \in Act(s)\) f.a.\ \(s \in S\).

\paragraph{Partial policies.}
A \emph{partial policy} is a partial function \(\psi\colon S \rightharpoonup Act\) s.t. \(\psi(s) \in Act(s)\) for all \(s \in \Dom(\psi)\), where \(\Dom(\psi)\) is \(\psi\)'s domain.
For MDP \(\M\) and partial policy \(\psi\), we define the \emph{induced MDP} as the largest MDP \(\M[\psi] \subseteq \M\) with actions \(Act'\) such that \(Act'(s) = \{\psi(s)\}\) if \(s \in \Dom(\psi)\) and \(Act'(s) = Act(s)\) otherwise.
Given two partial policies \(\psi\) and \(\psi'\), we say that \(\psi \subseteq \psi'\) if \(\Dom(\psi) \subseteq \Dom(\psi')\) and \(\psi(s) = \psi'(s)\) for all \(s \in \Dom(\psi)\); and \(\psi \subsetneq \psi'\) if \(\psi \subseteq \psi'\) and \(\psi \neq \psi'\).
The \emph{size} of a partial policy \(\psi\) is \(|\psi| := |\Dom(\psi)|\).

\paragraph{Specifications.}

We consider temporal specifications \(\varphi\) over MDPs, written \(\M \vDash \varphi\); in this paper, we highlight expected minimal reachability probability, an extension to, e.g., discounted rewards is straightforward, see \cref{app:expectedreward}.
We consider reachability to a set of \emph{target states} \(T \subseteq S\).
For an MC \(\D\), \(\Pr_\D(\lozenge T)\) denotes the probability that a path from \(s_I\) visits \(T\).
For an MDP \(\M\), we define \(\Pr^{\min}_\M(\lozenge T) := \min_\pi \Pr_{\M[\pi]}(\lozenge T)\) and \(\Pr^{\max}_\M(\lozenge T)\) analogously.
A \emph{specification} \(\varphi\) is either a \emph{reward specification} \(V^{\max}(\M) \bowtie \nu\) or a \emph{reachability specification} \(\Pr^{\min}_\M(\lozenge T) \bowtie \nu\), for a threshold \(\nu\) and comparison operator \(\bowtie \in \{<,\leq,\geq,>\}\).
We write \(\M \vDash \varphi\) if the corresponding inequality holds.

Additionally, we use the following notation: Let $\pi^\star$ be a worst-case full policy for $\varphi$ which is a policy maximizing $\Pr_{\M[\pi]}(\lozenge T)$ if $\varphi$ imposes an upper bound, and a policy minimizing $\Pr_{\M[\pi]}(\lozenge T)$ if $\varphi$ imposes a lower bound.

For the remainder, we fix some MDP \(\M\) over states \(S\).

\paragraph{Policy causes}
A policy cause in an MDP contains a set of state-action pairs that cause the satisfaction of a specification. 
 We  motivate our definition of policy cause by example.

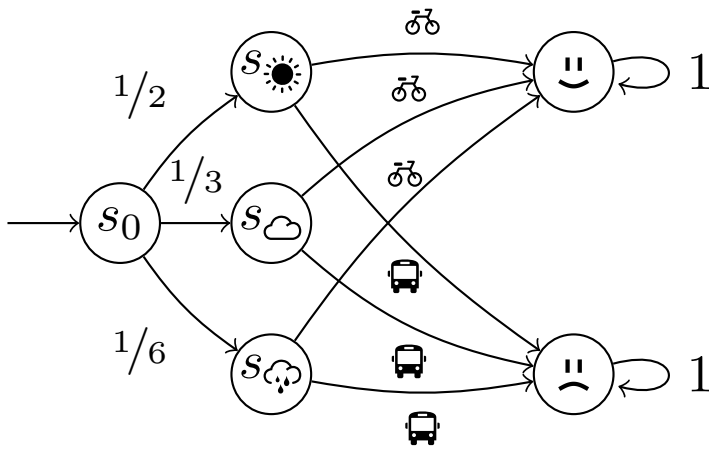
\begin{figure}
    \centering
\begin{tikzpicture}[MDP]
    \node[state, initial left] (s0) {$s_0$};
    \node[state] (sM) [above right=1.0cm and 1cm of s0] {$s_{\sunny}$};
    \node[state] (sT) [right=1cm of s0]                 {$s_{\cloudy}$};
    \node[state] (sW) [below right=1.0cm and 1cm of s0] {$s_{\rain}$};
    \node[state] (good) [above right=1.0cm and 2cm of sT] {\good};
    \node[state] (bad)  [below right=1.0cm and 2cm of sT] {\bad};
    \path[->] (s0) edge[bend left=10] node[above left] {\footnotesize $\nicefrac{1}{2}$} (sM);
    \path[->] (s0) edge node[above]      {\footnotesize $\nicefrac{1}{3}$} (sT);
    \path[->] (s0) edge[bend right=10] node[below left] {\footnotesize$\nicefrac{1}{6}$} (sW);
    \path[->] (sM) edge[bend left=10]  node[above] {\tiny $\bike$} (good);
    \path[->] (sM) edge[bend right=10] node[below] { \tiny $\bus$}  (bad);
    \path[->] (sT) edge[bend left=15]  node[above] {\tiny $\bike$} (good);
    \path[->] (sT) edge[bend right=15] node[below] {\tiny $\bus$}  (bad);
    \path[->] (sW) edge[bend left=10]  node[above] {\tiny $\bike$} (good);
    \path[->] (sW) edge[bend right=10] node[below] {\tiny $\bus$}  (bad);
    \path[->] (good) edge[loop right] node[right] {$1$} (good);
    \path[->] (bad)  edge[loop right] node[right] {$1$} (bad);
\end{tikzpicture}
        \caption{Charlie's Commute MDP}
    \label{fig:commute}
\end{figure}

\begin{rnexample}
    Consider the MDP in \cref{fig:commute}, which depicts Charlie's commute. Each day, it is sunny with probability \(\nicefrac{1}{2}\), cloudy with probability \(\nicefrac{1}{3}\), and rainy with probability \(\nicefrac{1}{6}\). Charlie is always punctual with the bike and always late with the bus. We ask: which choices would cause Charlie to be late with probability \(\leq 0.5\)? Two causes are an answer:
    \begin{itemize}
        \item Charlie takes the bike if it is sunny,
        \item Charlie takes the bike if it is cloudy and takes the bike if it is rainy. 
    \end{itemize}
    Either of these causes have the following properties:
    \begin{enumerate}
        \item The choices in the cause are \emph{sufficient} to make Charlie late with probability \(\leq 0.5\), 
        \item never taking the bike would make Charlie late with probability \(>0.5\),
        \item no true subset of choices satisfies (1) and (2).
    \end{enumerate}
\end{rnexample}
\begin{definition}[Policy Cause]
    \label{def:cause}
    Let  \(\psi\colon S \rightharpoonup \Act\) be a partial policy and $\varphi$ a specification. Policy \(\psi\) is a \emph{cause} of \(\varphi\) if
    \begin{description}
        \item[SC1] For all full policies \(\pi\) with \(\psi \subseteq \pi\), \(\mathcal{M}[\pi] \vDash \varphi\).
        \item[SC2] There exists a full policy \(\pi'\) s.t.\ \(\psi \not\subseteq \pi'\) and \(\mathcal{M}[\pi'] \not\vDash \varphi\).
        \item[SC3] No partial policy \(\psi' \subsetneq \psi\) satisfies SC1 and SC2 for \(\varphi\).
    \end{description}
\end{definition}

\begin{rnexample}
    All policy causes in \cref{fig:commute} for \(\varphi =\Pr(s_0 \vDash \diamond \bad) \leq 0.5 \) are : \(\{ (s_{\sunny}, \bike)\}\), \(\{ (s_{\cloudy}, \bike), (s_{\rain}, \bike)\}\).
\end{rnexample}

We are interested in small policy causes in MDPs.

\begin{mdframed}[style=MyFrame,nobreak=true]
\textbf{Problem Statement} (Smallest Cause).
Given an MDP \(\mathcal{M}\) and a specification \(\varphi\), find a cause \(\psi\colon S \rightharpoonup Act\) of \(\varphi\) such that \(|\psi|\) is minimal.
\end{mdframed}

\section{Properties of Policy Causes}
We now show that each satisfying policy induces a cause, make the link to HP causality precise and establish NP-completeness of the problem.

\subsection{Every Satisfying Policy Induces a Cause}
The following theorem establishes an existence property of policy causes: whenever some full policy violates the specification, every satisfying policy has a corresponding cause consisting only of its own action choices.
\begin{theorem}
\label{thm:causeforeverypolicy}
If some full policy violates \(\varphi\), then every full policy \(\pi\) with \(\mathcal{M}[\pi] \vDash \varphi\) has a cause \(\psi \subseteq \pi\).
\end{theorem}
To see the intuition, regard the full policy \(\pi\) itself as a partial policy: it satisfies \SCa{} trivially, since \(\pi\) is the only full policy extending itself.
Now remove action choices from \(\pi\) one at a time, as long as \SCa{} continues to hold for the reduced partial policy.
Since the MDP is finite, this process terminates; and since some policy violates \(\varphi\), \SCa{} fails for the empty partial policy, so the process must stop at some nonempty \(\psi\): this is \SCc{}.
\SCb{} then follows for free: removing \((s,\alpha)\) breaks \SCa{}, so some completion of \(\psi\setminus\{(s,\alpha)\}\) violates \(\varphi\), and since \SCa{} holds for \(\psi\), that completion cannot extend \(\psi\), giving exactly the witness \SCb{} needs.
Hence \(\psi\) is a cause of \(\varphi\).

The hypothesis that some policy violates \(\varphi\) is necessary: if every full policy satisfies \(\varphi\), no partial policy satisfies \SCb{}---not even the empty policy, since every full policy trivially extends it---so no cause of \(\varphi\) exists at all.

Thus, whenever a violating (\emph{a counterfactual}) policy exists, every satisfying policy \(\pi\) can be reduced to a cause \(\psi \subseteq \pi\).
This cause need not be unique, a policy may contain several incomparable causes.
This is the essence of \emph{actual causality}: the actual world is the full policy \(\pi\), and a violating full policy is the counterfactual world against which \(\pi\)'s choices are judged.
We make this connection precise next.

\subsection{Embedding into HP-style Causality}
We connect \cref{def:cause} to Halpern and Pearl's actual causality~\cite{DBLP:conf/uai/HalpernP01}, which gives a principled, counterfactual account of when action choices are jointly necessary and minimal for an effect.
For simplicity, we consider minimal reachability probabilities below; other specifications are handled analogously via their Bellman operator.
Let \(S_{=0}\) and \(S_{=1}\) be the states that reach the target with probability 0 and 1, respectively, under every policy, and \(S_? := S \setminus (S_{=0} \cup S_{=1})\) the rest.
For a partial policy \(\psi'\), let \(\pi^\star_{\psi'}\) denote its worst-case full-policy extension.
As standard, we use a so-called \emph{Structural Causal Model} (SCM) to make this correspondence precise: an SCM separates the variables the model determines (\emph{endogenous}) from those it takes as given (\emph{exogenous}), and fixes how the former follow from the latter, so that comparing the actual assignment against counterfactual ones is well defined.
\begin{definition}[SCM]
Given an MDP \( \M = (S, s_I, Act, \mathcal{P}, R)\), its \emph{structural causal model} for policy causality is defined as follows.
For each state \(s \in S_?\), the \emph{endogenous variables} are an action variable \(A_s \in \Act(s)\), the action chosen at \(s\), and a state-value variable \(x_s \in [0,1]\), the reachability probability from \(s\) onward.
The \emph{exogenous variables} are \(x_s \in \{0,1\}\) for \(s \in S_{=0} \cup S_{=1}\).
A \emph{context} \(\vec u\) assigns values to the exogenous variables; here the context is unique, fixing each \(x_s\) to the appropriate value in $\{0,1\}$.
The \emph{structural equations} determine each endogenous \(x_s\) via the Bellman operator, taking the least solution of:
\begin{align*}
    x_s &= \textstyle\sum_{s' \in S} \mathcal{P}(s, A_s, s') \cdot x_{s'}, \qquad s\in S_?.
\end{align*}
A context together with an assignment to the action variables fixes every \(x_s\), defining a \emph{causal setting} \((\M^{SCM},\vec u)\).
The \emph{effect} is the specification \(x_{s_I} \bowtie \nu\).
\end{definition}
In a causal setting \((\M^{SCM},\vec u)\), an assignment \(\vec X=\vec x\) to a subset of endogenous variables is an \emph{actual cause} of an effect \(\varphi\) if \(\vec X=\vec x\) and \(\varphi\) both hold in \((\M^{SCM},\vec u)\) (\textbf{AC1}); some counterfactual assignment to \(\vec X\), together with a setting \(\vec w\) of the remaining endogenous variables, falsifies \(\varphi\), while restoring \(\vec X\) to \(\vec x\) and keeping the remaining variables at \(\vec w\) restores \(\varphi\) (\textbf{AC2}); and no strict subset of \(\vec X=\vec x\) satisfies AC1 and AC2 (\textbf{AC3}).
A weaker notion of policy causality can be mapped directly to the modified HP definition~\cite{DBLP:conf/ijcai/Halpern15}.
Our notion of policy cause differs in its treatment of minimality: whereas HP's \textnormal{AC3} evaluates subsets under the given causal setting, policy \textnormal{SC3} recomputes a worst-case policy extension $\pi^\star_{\psi'}$ for each subpolicy $\psi'$.

\begin{rnexample}
We exemplify the difference between AC3 and SC3.
Consider the MDP in~\cref{fig:commute}, with $T=\{\good\}$ and $\varphi = \Pr(\lozenge T)\geq \nicefrac{1}{2}$.
Suppose Charlie actually plays \(\pi = \{s_{\sunny}\mapsto \bus, s_{\cloudy}\mapsto\bike, s_{\rain}\mapsto\bike\}\), and consider the partial policy $\psi=\{s_{\cloudy}\mapsto\bike, s_{\rain}\mapsto\bike\} \subseteq \pi$.
Note that \(\psi\) is a minimal cause under SC3, but not under AC3.
Under AC3, \(\{s_{\rain}\mapsto\bike\}\) would already count as a cause, making $\psi$ non-minimal.
This is despite the fact that taking the bike when it rains does not alone guarantee being on time with probability \(\nicefrac{1}{2}\), as it only rains \(\nicefrac{1}{6}\) of the time.
By contrast, SC3 drops a choice from a cause only if the remaining choices still guarantee the specification.
\end{rnexample}

This weaker notion does allow the direct mapping:
\begin{theorem}[Policy causes as actual causes]
    \label{thm:causeasac}
    Let \(\psi\) be a policy cause of \(\varphi\) in \(\M\) under the weaker, single-policy interpretation of \textnormal{SC3}, and let \(\M^{SCM}\) be the associated SCM with its (unique) context \(\vec u\).
    For a worst-case policy \(\pi^\star \supseteq \psi\), \(\psi\) is an actual cause of \(\varphi\) in \((\M^{SCM}, \vec u)\).
    Moreover, \textnormal{SC1}--\textnormal{SC3} establish \textnormal{AC1}--\textnormal{AC3}, respectively, where \textnormal{SC3} evaluates every strict subpolicy under this fixed \(\pi^\star\) instead of its own worst-case extension.
\end{theorem}
Intuitively, \textnormal{SC1} matches \textnormal{AC1} because both require the cause and the effect to hold together in the actual setting; \textnormal{SC2} matches \textnormal{AC2} because both require some counterfactual change that falsifies the effect; and \textnormal{SC3} matches \textnormal{AC3} because both require minimality, here with every subpolicy evaluated under the same fixed \(\pi^\star\).
A complete formalization is given in \cref{thm:weakac} (\cref{app:pctoac}).
From here on, we will use the (stronger) policy causality from \cref{def:cause}.

\subsection{Computational Complexity}
\begin{theorem}
    The associated decision problem of Smallest Cause is NP-complete.
    \label{thm:npcomplete}
\end{theorem}
Membership in NP holds because checking whether a partial policy \(\psi\) is a cause can be done in polynomial time: \SCa{} and \SCb{} each reduce to a single model-checking query, and given \SCa{} and \SCb{}, \SCc{} holds iff removing any single pair from \(\psi\) breaks \SCa{}, which takes \(|\psi|\) further queries.
A candidate cause is therefore a polynomial-size certificate checkable in polynomial time.
Hardness is shown via a reduction from vertex cover,   hardness already holds for almost-sure reachability specifications, so irrespectively of the threshold and for acyclic MDPs.
Using an analogous construction, we observe that the problem does not get any easier if a full, satisfying policy is already fixed.
\begin{theorem}
    Given a full policy \(\pi\) such that \(\M[\pi] \vDash \varphi\), the associated decision problem of finding a cause \(\psi \subseteq \pi\) such that \(\psi\colon S \rightharpoonup \Act\) and \(|\psi|\) is minimal is NP-complete.
    \label{thm:npcomplete2}
\end{theorem}

\section{Algorithms for Policy Causes}
\label{sec:algos}
Given the intrinsic hardness of the problem, we investigate two orthogonal algorithms to compute policy causes: One based on an MILP encoding and one based on QuickXPlain.
In this section, we assume some violating policy exists.

\subsection{MILP Encoding}
\label{sec:milp}
We encode the Smallest Cause problem into an MILP for the specification \(\varphi = \Pr(s_0 \vDash \diamond\bad) \leq \nu\) in the example in~\cref{fig:commute}, i.e., showing that the reachability probability is below a threshold.
\Cref{sec:milpproofs} contains similar encodings for maximizing reachability probabilities and for expected rewards.
We introduce a variable \(x_s \in [0,1] \subseteq \mathbb{R}\) for $s \in S$, representing an upper bound on the maximal probability to reach \(\bad\) with the cause fixed.
Moreover, for all \((s, a) \in S_? \times \Act\), we introduce integer variables \(z_s \in \{0,1\}\) and \(y_{s,\alpha} \in \{0,1\}\).
A pair $s,\alpha$ is in the cause, iff $z_s =1$ and \(y_{s, \alpha}=1\).
The constraints are:
\begin{align}
& \mathrm{minimize} \quad \textstyle \sum_{s \in S_?} z_s\quad \text{ s.t.\ } \tag{1} \label{c1} \\
& x_{s_0} \leq \nu,  \tag{2} \label{c2}  \\
& x_s = p & & s {\in} S_{=p}, p {\in} \{0, 1\}, \tag{3}\label{c4}\\
& \sum_{\alpha \in \Act(s)} y_{s,\alpha} = z_s  & & s \in S_?, \; \tag{4} \label{c3} \\
&  x_s {\geq} \sum_{s' \in S} P(s, \alpha, s') x_{s'} {-} z_s {+} y_{s,\alpha} & &  s {\in} S_?, \alpha {\in} \Act(s).
\tag{5} \label{c5}
\end{align}
\Cref{c3} ties \(z_s\) to the chosen action: exactly one \(y_{s,\alpha}\) is set to \(1\) when \(z_s=1\), and none when \(s\) is left open.
States outside \(S_?\) already have a fixed, known value and are never worth including (\cref{c4}).
\Cref{c5} instantiates one inequality per action, bounding \(x_s\) from below by \(\sum_{s'} P(s,\alpha,s')\,x_{s'}\).
If \(y_{s,\alpha}=0\) while \(z_s=1\) the constraint reduces to \(x_s \geq \sum_{s'} P(s,\alpha,s')\,x_{s'} - 1\), which is vacuous, so \(\alpha\) has no effect on \(x_s\).
Otherwise the offset \(-z_s+y_{s,\alpha}\) cancels and \cref{c5} reduces to the standard Bellman inequality \(x_s \geq \sum_{s'} P(s,\alpha,s')\,x_{s'}\).
\Cref{c2} checks the bound against the threshold at \(s_0\).
Minimizing \cref{c1} then finds the smallest such cause, i.e., the fewest fixed pairs for which every completion still reaches \(\bad\) with probability at most \(\nu\).

We provide a worked example in \cref{sec:instantiatedmilp}.

\begin{theorem}
    \label{thm:milp}
    Every optimal solution of the MILP in Eqs.~\eqref{c1}--\eqref{c5} induces a smallest cause; conversely, every smallest cause corresponds to an optimal solution of the MILP.
\end{theorem}
Solving the MILP yields a globally smallest cause, assuming that constructing the MILP in memory is feasible. MILP solvers do provide intermediate solutions that satisfy \SCa{} and \SCb, but not necessarily \SCc. 

\subsection{Anytime Algorithm}
\label{sec:xplain}

\begin{figure}
    \centering
\begin{tikzpicture}[
    box/.style={draw, rounded corners, minimum width=1cm, minimum height=0.5cm, align=center, font=\small},
    data/.style={font=\small\itshape},
    arr/.style={->, thick}
]
    \node[box] (gen)   at (0,0)   {Generator \\ \tiny Random};
    \node[box] (cause) at (3,0)   {Minimizer \\ \tiny QuickXPlain};
    \node[box, dashed] (pool) at (6,0) {Current Smallest\\Cause };
    \draw[arr] (gen) -- node[above, data, align=center] {policy} (cause);
    \draw[arr] (cause) -- node[above, data] {cause} (pool);
\end{tikzpicture}
    \caption{Anytime algorithm for generating causes}
    \label{fig:pipeline}
\end{figure}
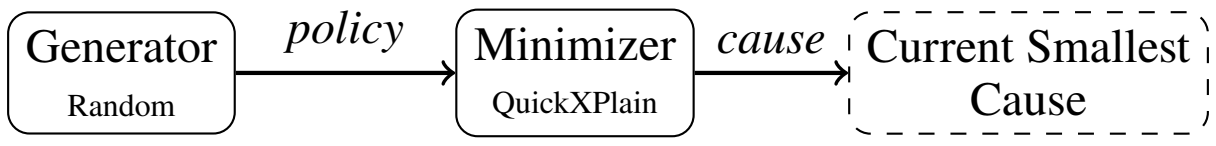

We develop a problem-specific anytime algorithm based on individual MDP evaluation calls, following the pipeline in \cref{fig:pipeline} and \cref{thm:causeforeverypolicy}.
A \emph{generator} produces policies or partial policies that satisfy the specification, and a \emph{minimizer} turns each into a cause by removing state-action pairs until it is minimal; we keep the smallest cause found so far.
 
\paragraph{Generator.}
The generator produces satisfying, not necessarily optimal, full policies. As there is no clear relation between a policy and its minimal causes, we aim to sample without bias, starting from an optimal policy and running concurrently with the minimizers for the full time budget.
Recent work~\cite{samplingpolicies} provides a Gibbs sampler~\cite{roberts2004general}:
\begin{definition}[MCMC Transition Procedure]
    \label{def:mcmctrans}
    Given a satisfying policy \(\pi\), we transition to a new policy \(\pi'\) as follows:
    \begin{enumerate}
        \item Draw a state \(s \sim \mathrm{Unif}(S)\).
        \item Draw an action \(\alpha \sim  \mathrm{Unif}(\Act(s))\).
        \item Define \(\pi'\) s.t. \(\pi'(s)=\alpha\) and \(\forall s' \in S \setminus \{s\}. \pi'(s') = \pi(s')\).
        \item If \(\M[\pi'] \not\vDash \varphi\), go to 2 (keeping the same \(s\)).
        \item Step to \(\pi'\).
    \end{enumerate}
\end{definition}
\begin{theorem}
    \label{thm:samplepolicies}
    The procedure in \cref{def:mcmctrans} (asymptotically) uniformly samples random satisficing MDP policies.
\end{theorem}

\paragraph{Minimizer.}
For step (2), we minimize a satisfying full policy \(\pi\) into a cause \(\psi \subseteq \pi\); this problem is NP-complete (\cref{thm:npcomplete2}), so we favor speed over global minimality and use a heuristic minimizer based on QuickXPlain~\cite{DBLP:conf/aaai/Junker04}.
Intuitively, the QuickXPlain-based minimizer removes state-action pairs from the full policy in a divide-and-conquer fashion.
More details about QuickXPlain are given in \cref{app:anytime}.
QuickXPlain is applicable here because \SCa{} is monotone over partial policies. \SCb{} and \SCc{}  follow once \(\psi\) is inclusion-minimal:
\begin{theorem}
    \label{thm:findcause}
    \textsc{FindCause} (\cref{alg:quickxplain}) returns a cause.
\end{theorem}

QuickXPlain does not guarantee a globally minimal cause: it returns the most preferred cause under a given preference order \(\prec\), so the ordering directly determines the quality and cost of the result. Both its worst-case bound of \(2k\log_2(\nicefrac{n}{k})+2k\) and best-case bound of \(\log_2(\nicefrac{n}{k})+2k\) evaluation calls grow with the size of the returned cause \(k = |\psi|\) for \(n = |\pi|\), and these calls dominate runtime in practice, so a preference order that places likely-critical state-action pairs early tends to be both smaller and cheaper to find. We therefore use several preference orders, based on (1) the occupation measure under \(\pi\), (2) the difference between \(\pi\)'s value at a state and the worst case, (3) the product of (1) and (2), (4) a breadth-first order, or (5) random.

\section{Experiments}
\label{sec:experiments}

This section evaluates the effectiveness and scalability of our approach for identifying policy causes in MDPs.
Our experiments are designed around three research questions.
\textbf{Q1} asks whether policy causes provide useful diagnostic information, which we examine qualitatively on two benchmarks previously used to motivate explanations.
\textbf{Q2} asks how the size of minimal causes varies across models and property thresholds.
\textbf{Q3} asks how efficiently the algorithms from \cref{sec:algos} find causes at scale, across 24 benchmarks.
Code and data are publicly available.\footnote{Code, data: \url{https://doi.org/10.5281/zenodo.24836627}}

\subsection*{Q1: Do policy causes yield diagnostic information?}
We first ask whether policy causes provide useful diagnostic information: are they significantly smaller than the full MDP, and do they relate to the fixed property in a meaningful way?
We consider this qualitatively on two benchmarks previously used to motivate \textbf{(1)}  attribution scores in MDPs and \textbf{(2)} path-based actual causality in Markov chains. On the former, we additionally compare against these attribution scores, highlighting that the two types of diagnostic information are independently valuable.

\subsubsection{(1) Loan applications}
We consider loan application MDPs~\cite{DBLP:journals/corr/abs-2605-09780}. In these MDPs, an application moves between stages, such as consultation or resubmit, before being granted or rejected.

\emph{The model.}
We focus on their running example, with 10 states and 4 nontrivial choices, as it is simple enough to display (\cref{fig:application-mdp}).
We investigate policy causes for $\varphi = \Pr(\lozenge\{\mathrm{Granted}\}) \geq \nu$ at thresholds $\nu\in\{0.85,0.90,0.98\}$.

\emph{The cause.}
At $\nu=0.85$, the singleton cause $\{\mathrm{Consultation}\mapsto\mathrm{Apply}\}$ suffices: guaranteeing that every applicant who reaches consultation goes on to apply, rather than giving up in frustration, already secures this success rate, regardless of how the process reaches or leaves consultation.
A higher guarantee requires more.
At $\nu=0.90$, smallest causes have size two, combining $\mathrm{Consultation}\mapsto\mathrm{Apply}$ with one of $s_0\mapsto\mathrm{Consult}$, $\mathrm{Error}\mapsto\mathrm{Consult}$, or $\mathrm{Rework}\mapsto\mathrm{Submit}$, each closing off a different point at which the process could otherwise end in an outright quit.
At $\nu=0.98$, smallest causes have size three: this highest guarantee must close off every remaining point where the process could quit, not just one.

\emph{Comparison with attribution scores.}
\citet{DBLP:journals/corr/abs-2605-09780} provide a diagnosis using state-importance intervals, which measure how frequently states occur on successful executions across policies.
For example, $\mathrm{Application}^{+}$ has importance $(1,1)$ because every successful execution passes through it, whereas $\mathrm{Angry}$ has importance $(0,0)$.
Such scores reveal structural bottlenecks and policy sensitivity, but do not necessarily identify a repair: even though $\mathrm{Application}^{+}$ is maximally important, no alternative action is available there.
Policy causes instead identify minimal actionable assignments, such as $\mathrm{Consultation}\mapsto\mathrm{Apply}$ and $\mathrm{Rework}\mapsto\mathrm{Submit}$, that can be targeted through process improvements.

\begin{figure}
    \centering
    \resizebox{0.75\linewidth}{!}{%
    \begin{tikzpicture}[
        >=stealth,
        mdpstate/.style={
            ellipse,
            draw,
            minimum width=2.4cm,
            minimum height=0.75cm,
            inner sep=2pt
        },
        choice/.style={
            circle,
            draw,
            fill=white,
            minimum size=5pt,
            inner sep=0pt
        },
        every edge/.style={draw,->},
        every node/.style={font=\small}
    ]

    \node[mdpstate, minimum width=1.1cm] (s0) at (0,0) {$s_0$};
    \node[mdpstate] (application) at (-3.0,-2.0) {Application};
    \node[mdpstate, minimum width=1.5cm] (error) at (0.3,-1.7) {Error};
    \node[mdpstate] (consultation) at (-0.8,-3.2) {Consultation};
    \node[mdpstate] (applicationPlus) at (-0.8,-5.0)
        {$\mathrm{Application}^{+}$};
    \node[mdpstate, minimum width=1.5cm] (angry) at (1.8,-4.6) {Angry};
    \node[mdpstate, minimum width=1.7cm] (rework) at (-0.8,-6.6) {Rework};
    \node[mdpstate, minimum width=2.0cm] (resubmit) at (-0.8,-8.3)
        {Resubmit};
    \node[mdpstate, minimum width=1.8cm] (granted) at (-3.3,-10.0)
        {Granted};
    \node[mdpstate, minimum width=1.9cm] (rejected) at (2.7,-10.0)
        {Rejected};

    \node[choice] (s0Apply) at (-1.3,-0.8) {};
    \node[choice] (s0Consult) at (1.6,-0.85) {};
    
    \node[choice] (applicationProvider) at (-3.0,-2.9) {};
    
    \node[choice] (errorConsult) at (-0.3,-2.45) {};
    \node[choice] (errorQuit) at (1.45,-2.5) {};
    
    \node[choice] (consultationApply) at (-0.8,-4.0) {};
    \node[choice] (consultationAngry) at (0.9,-3.9) {};
    
    \node[choice] (angryQuit) at (2.5,-5.5) {};
    
    \node[choice] (applicationPlusProvider) at (-0.8,-5.8) {};
    
    \node[choice] (reworkSubmit) at (-0.8,-7.4) {};
    \node[choice] (reworkQuit) at (0.9,-7.4) {};
    
    \node[choice] (resubmitProvider) at (-0.8,-9.15) {};

    \path
    (s0) edge node[above left] {Apply} (s0Apply)
    (s0Apply) edge node[above left] {$0.95$} (application)
    (s0Apply) edge node[above right] {$0.05$} (error)
    
    (s0) edge node[above right] {Consult} (s0Consult)
    (s0Consult) edge[out=-80,in=20]
        node[xshift=4.5mm, yshift=4mm] {$1$} (consultation);

    \path
    (application) edge node[left] {Provider} (applicationProvider)
    (applicationProvider) edge[bend left=10]
        node[above] {$0.5$} (consultation)
    (applicationProvider) edge[bend right=25]
        node[left] {$0.5$} (applicationPlus);

    \path
    (error) edge node[left] {Consult} (errorConsult)
    (errorConsult) edge node[left] {$1$} (consultation)
    
    (error) edge node[xshift=5mm] {Quit} (errorQuit)
    (errorQuit) edge[out=-20,in=25]
        node[right] {$1$} (rejected);

    \path
    (consultation) edge node[left] {Apply} (consultationApply)
    (consultationApply) edge node[right] {$1$} (applicationPlus)
    
    (consultation) edge node[above right] {Angry} (consultationAngry)
    (consultationAngry) edge node[above right] {$1$} (angry);

    \path
    (angry) edge node[right] {Quit} (angryQuit)
    (angryQuit) edge[out=-60,in=45]
        node[right] {$1$} (rejected);

    \path
    (applicationPlus) edge
        node[right] {Provider} (applicationPlusProvider)
    (applicationPlusProvider) edge
        node[right] {$0.1$} (rework)
    (applicationPlusProvider) edge[out=200,in=90]
        node[left] {$0.9$} (granted);

    \path
    (rework) edge node[left] {Submit} (reworkSubmit)
    (reworkSubmit) edge node[right] {$1$} (resubmit)
    
    (rework) edge node[above right] {Quit} (reworkQuit)
    (reworkQuit) edge[out=-35,in=115]
        node[right] {$1$} (rejected);

    \path
    (resubmit) edge node[left] {Provider} (resubmitProvider)
    (resubmitProvider) edge
        node[above left] {$0.8$} (granted)
    (resubmitProvider) edge
        node[above right] {$0.2$} (rejected);

    \path
    (granted) edge[loop left] node[left] {$1$} (granted)
    (rejected) edge[loop right] node[right] {$1$} (rejected);
    
    \end{tikzpicture}
    }
    \caption{Loan application MDP~\cite{DBLP:journals/corr/abs-2605-09780}.}
    \label{fig:application-mdp}
\end{figure}

\subsubsection{(2) Lunar lander}
This case is based on the Lunar Lander environment from {\sf \small OpenAI Gym}~\cite{openaigym}, previously used by~\citet{DBLP:conf/vmcai/RafieioskoueiRB26} to investigate critical states under a fixed policy; here, we instead consider the underlying MDP.

\emph{The model.}
The system models a capsule during its final approach to a landing pad, where at each step the controller selects \texttt{noop}, \texttt{left engine}, \texttt{right engine}, or \texttt{main engine}, determining which thrusters fire.
We construct a learned MDP with 9433 states from simulations of several learned controllers, details are in \cref{app:LunarLanderDetails}.
We investigate policy causes for $\varphi = \Pr(\lozenge\{\mathrm{bad}\}) \leq  0$, i.e., a guarantee that the lander never crashes.

\begin{figure}[t]
    \centering

    \begin{subfigure}{\columnwidth}
        \centering
        \includegraphics[width=\linewidth]{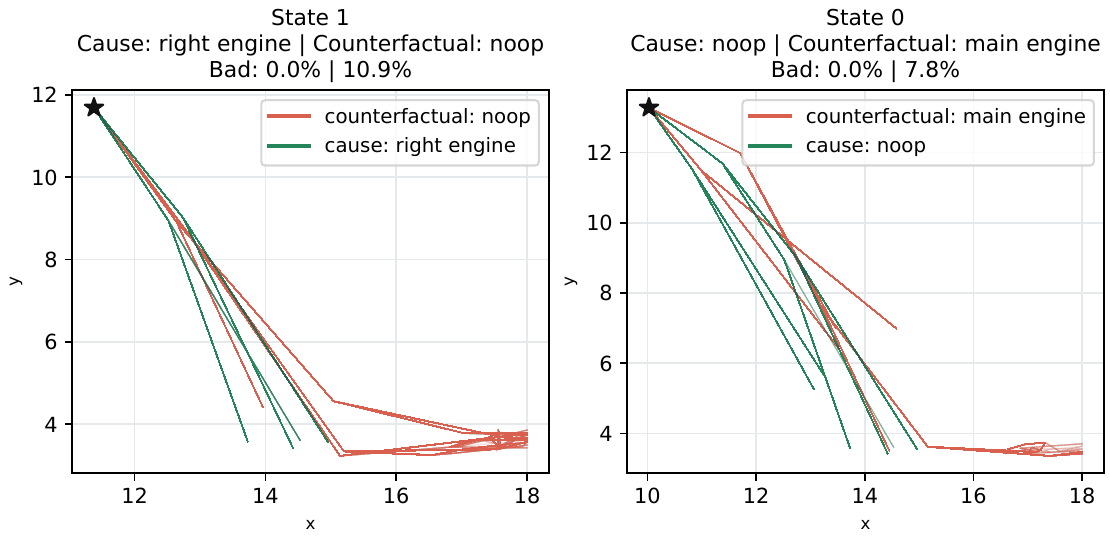}
        \caption{Simulated extended trajectories: Green indicates results of the prescribed action, red indicates counterfactual actions.}
        \label{fig:action_trajectories}
    \end{subfigure}

    \vspace{0.5em}

    \begin{subfigure}{\columnwidth}
        \centering
        \includegraphics[width=\linewidth]{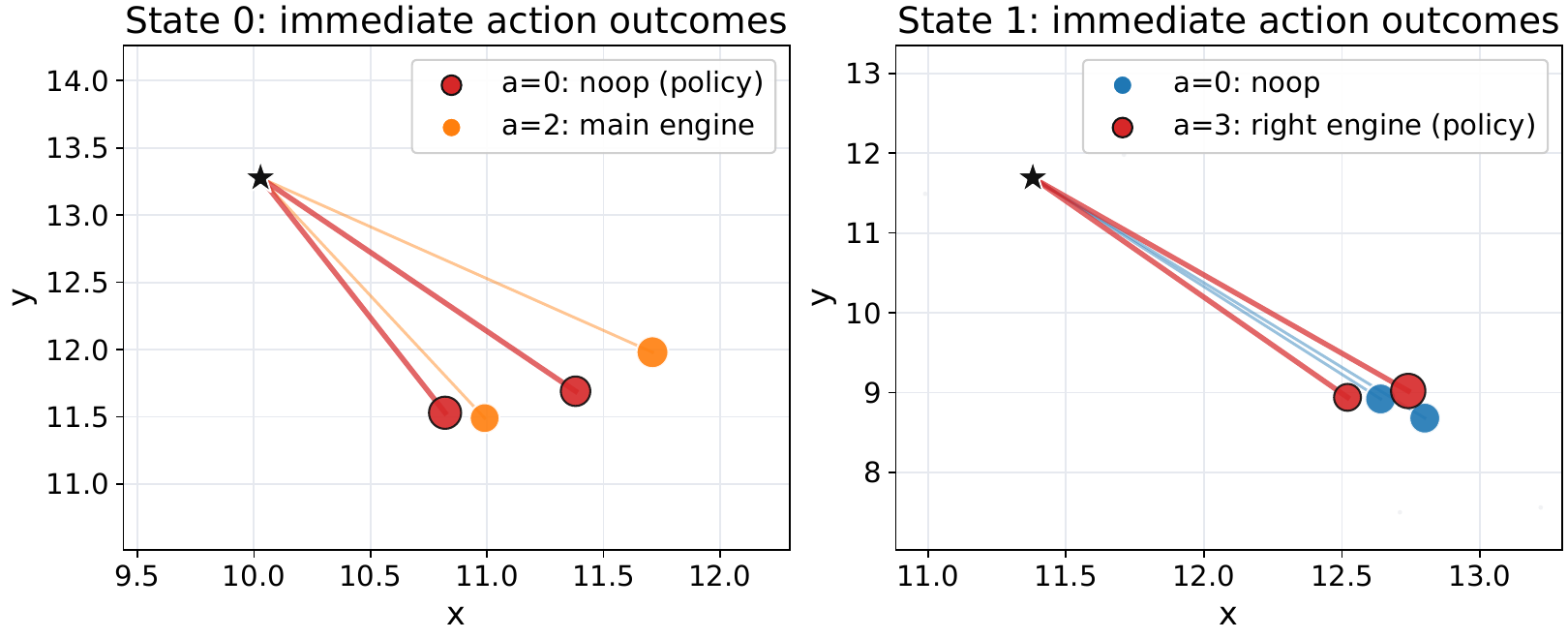}
        \caption{Immediate action outcomes}
        \label{fig:action_cards}
    \end{subfigure}

    \caption{Effects of choices in a cause of the Lunar Lander shown on 2D positional coordinates.}
    \label{fig:causal_analysis}
\end{figure}

\emph{The cause.}
We find $\psi = \{A_{s_0} \mapsto \texttt{noop},\ A_{s_1}\mapsto \texttt{right engine}\}$ to be a policy cause.
Enforcing these two state-action pairs reduces the global failure probability from $0.2086$ to $0$.
The cause reflects two distinct failure modes, each blocked by one of the two jointly necessary decisions.
The lander begins nearly above the landing pad with substantial downward and rightward velocity.
Firing the main engine in $s_0$ can slow its descent enough that it fails to land within the time limit.
After selecting \texttt{noop}, the lander may reach $s_1$, where firing the right engine reduces its horizontal velocity and prevents it from overshooting the pad.
Although the immediate effects of the actions in the cause, as seen in~\cref{fig:action_cards}, do not make their significance apparent, simulations of the complete trajectories in~\cref{fig:action_trajectories} show that alternative choices can leave the lander airborne until timeout or cause it to overshoot the landing pad and crash.
Despite the size of the MDP, the resulting explanation remains compact, interpretable, and directly connected to the controller's behavior.

\medskip

\subsection*{Q2: Effect of thresholds on policy causes}
Next, we explore the effects of changing the thresholds of the properties on the smallest found cause sizes across a varied set of case studies. We evaluate on a set of eight benchmarks from \cite{DBLP:conf/tacas/HartmannsKPQR19,DBLP:conf/cav/JungesJS20}, ICU-Sepsis~\cite{DBLP:conf/rlc/ChoudharyGT24}, and larger instances of the loan model and lunar lander from Q1.
Overall, this results in 24 MDPs with 205 to 2.9M states, see \cref{app:benchmarks} for details. For Q2, we run all experiments once with threshold percentiles \(p \in \{.1, .2, \ldots, .8, .9, .95, .99\}\), where each percentile $p$ sets the threshold to $\nu = P_{\min} + p\cdot(P_{\max}-P_{\min})$, i.e., relative to the probability range between $P_{\min}$ and $P_{\max}$ of satisfying the property for each model. We run all methods on two cores of an AMD Ryzen Threadripper PRO 5965WX with 16GB RAM. We parse, construct, and evaluate all MDPs using Storm~1.13.2 \cite{DBLP:journals/sttt/HenselJKQV22} and solve MILPs using Gurobi 13.0.2 using default settings.

\cref{fig:relative-cause-size-threshold} shows how changing the property threshold affects the upper bound of the cause sizes in all benchmarks. We show the minimum found between the anytime algorithm and the MILP; a filled point means that the MILP proved this upper bound optimal.
While increasingly strict properties result require increasingly more state-action pairs required in the partial policy, the rate at which this increases varies greatly for each model, see also \cref{app:causesizes}.

\subsection*{Q3: Efficiency of the algorithms}

We investigate the performance of the algorithms introduced in \cref{sec:algos}. To this end, we run the algorithms once for a fixed time budget and compare the found cause-size upper bounds on the same benchmarks as Q2 including five scaling instances of four of these benchmarks (see \cref{app:benchmarks}).
We consider (the harder) threshold percentiles \(\{.8, .95, .99\}\) and different algorithm configurations. For each, we  record the best cause-size upper bound found within 60 seconds and 15 minutes, respectively.
We compare four configurations: \textsc{MILP} (\cref{sec:milp}); \textsc{Anytime} (\cref{sec:xplain}), which runs all preference-order minimizers concurrently on a shared budget; \textsc{Anytime Virtual-Best}, which uses an unrealistic, in-hindsight-optimal preference order and is detailed in \cref{app:anytimeconfigs}; and \textsc{Greedy}, which starts from an optimal policy and removes its state-action choices in a fixed arbitrary order, keeping each removal whenever the remaining partial policy still satisfies SC1.

\input{images/scalability_plots}

\paragraph{Results.}
\Cref{fig:progress-signed-ratio-selected} compares the cause size upper bounds reported after 60 seconds (top row) and 15 minutes (bottom row), pairwise between configurations.
The columns compare \textsc{Anytime} with \textsc{MILP} and \textsc{Greedy}, respectively.
If any method finds a cause size upper bound of \(k\), this means that it has found a partial policy that can be minimized to a cause of size at most \(k\).
In the case of the MILP, this is the incumbent upper bound; in the case of the other algorithms, this is reported when verifying the corresponding MDP.
For instances resolved by both methods, the ratio between these $k$s is shown.
Methods unresolved by one method are on the respective NR line, methods unresolved by both methods are shown as an X on the line labeled \enquote{same}.

\emph{\textsc{Anytime} vs. \textsc{MILP}.}
The results show that these approaches have different strengths.
\textsc{MILP} is very effective on some models, such as pacman, but its global formulation can lead to prohibitive memory cost, such as in evade, where only \textsc{Anytime} can find upper bounds.
\textsc{Anytime} produces substantially smaller results on some refuel instances, and resolves evade instances where \textsc{MILP} runs out of memory during the presolve phase.
Out of the 72 instances, \textsc{MILP} found 29 globally minimal causes, whereas \textsc{Anytime} cannot verify global minimality, an additional strength of \textsc{MILP}.

\emph{\textsc{Anytime} vs. \textsc{Greedy}.}
Compared with \textsc{Greedy}, \textsc{Anytime} sometimes takes longer to obtain an initial upper bound, but after 15 minutes, it (weakly) dominates, finding smaller or equal upper bounds in every benchmark.
We conjecture that this is because \textsc{Greedy} removes one state-action pair at a time until no further pair can be removed, whereas \textsc{Anytime}'s QuickXPlain-based minimizer first checks whether a cause about half the size of the current best known cause already suffices, letting it reach small bounds more directly.

\emph{\textsc{Anytime}: \textsc{Default} vs. \textsc{Virtual-Best}.}
\Cref{app:anytimeconfigs} compares \textsc{Anytime} against this in-hindsight-optimal ordering. In summary, the default configuration used  is reasonable, though not optimal for every individual benchmark.

\section{Related Work}
\label{sec:related}
We consider related work on diagnostic information in process models, grouped into notions of causality and alternative explanations for decision-making.
\subsection{Notions of Causality}
HP actual causality has been widely used to explain system executions, e.g.,~\cite{DBLP:journals/tcad/RafieioskoueiB24,DBLP:conf/acsos/ReydDD25,DBLP:conf/atva/BeutnerFFS23,DBLP:conf/cav/CoenenDFFHHMS22}; we focus on Markov chains and MDPs.

Closest to our work is feature causality~\cite{DBLP:journals/jss/DubslaffWBA24}: both notions are variants of HP actual causality, but feature causality identifies partial feature configurations sufficient for an effect, whereas we specialize to MDP policies.
We provide scalable algorithms; our experiments handle up to hundreds of thousands of endogenous variables, in contrast to their experiments with up to 40 variables (features).

\citet{DBLP:conf/icalp/BaierD0JMPZ21} introduce a state-based definition of probabilistic causality inspired by HP causality to explain behavior in MCs, and \citet{DBLP:conf/vmcai/RafieioskoueiRB26} develop efficient methods for identifying such probabilistic actual causes (PAC)~\cite{fg17}.
In contrast to these state-based accounts, \citet{DBLP:journals/cit/DebbiB13} apply HP causality to path-based counterexamples in DTMCs.
\citet{DBLP:conf/aies/TriantafyllouSR22} define causes as sets of time-indexed agent actions in partially observable MDPs; our policy causes are not bound to time steps.
\citet{DBLP:conf/atal/NashedMGZ23} use HP causality to identify MDP variables that cause an agent's actions.

Beyond HP-style actual causality, \citet{DBLP:journals/corr/abs-2606-29681, DBLP:conf/uai/OuraI25} use the notion of probability-raising causality to identify causes of reachability and evaluate predictors in MDPs.
\citet{DBLP:conf/aaai/BaierKPZ25} define probability-raising policies that induce behaviors under which reaching predictor states raises the probability of a specified effect.

\subsection{Explanations for Decision Making}
Several other works produce explanations for decisions in stochastic systems.
\citet{DBLP:conf/ijcai/KobialkaGLATJ25} start from a given policy and apply minimal changes to reduce the probability of reaching undesirable states, yielding \emph{counterfactual strategies}.
\citet{DBLP:conf/nips/TsirtsisDR21} similarly intervene on actions to identify alternative sequences that could have produced better outcomes.
\citet{DBLP:conf/aaai/Madumal0SV20,DBLP:conf/ijcai/YuRX23} learn causal models from experience to explain agents' actions and their long-term effects on rewards through counterfactual reasoning.
\citet{DBLP:conf/icra/FengGCT18} use structured language to explain behaviors that lead to specification violations in MDPs.
Shapley values~\cite{shapley1953value} have been used to attribute importance to states, executions, or model parameters~\cite{DBLP:journals/corr/abs-2605-09780,DBLP:conf/aaai/Baier0M21,Baier2025}, but not to policies.

Probabilistic counterexamples can be state-based, such as critical subsystems in MDPs~\cite{DBLP:journals/tcs/WimmerJAKB14}, which ask for a minimally sufficient set of states that, unlike policy causes, may contain noncritical decisions as well, or path-based~\cite{DBLP:journals/tse/HanKD09}.

Like policy causes, permissive policies~\cite{DBLP:journals/corr/DragerFK0U15}, and shields~\cite{DBLP:journals/cacm/KonighoferBJJP25} all involve restricting the action space. 
In permissive policies, action restrictions are optimized according to a penalty scheme, while shields are often constructed to be as permissive as possible while ensuring a safety specification.
A policy cause can induce a shield or permissive policy, but shields or permissive policies may fail to satisfy the counterfactual and minimality conditions for a policy cause.

\section{Conclusion}
This paper introduces policy causality: partial policies that are jointly sufficient and necessary to satisfy a specification in an MDP, and that we show to be actual causes in the sense of Halpern-Pearl.
While computing policy causes is NP-hard, we provide two effective algorithms.
Experiments show both algorithms are effective in complementary regimes, and that the resulting causes provide actionable diagnostic information.
Future work includes extending policy causality to richer specifications, e.g., LTL, and to stochastic or history-dependent policies, as required, e.g., for chance-constrained MDPs.

\section*{Acknowledgments}
This work is partially sponsored by the United States NSF Awards CCF 2422013 and CCF 2320050.

\bibliography{literature}
\clearpage
\newpage
\newpage
\newpage
\appendix

\section*{Appendix}
\paragraph{Notation}
We denote the transition function of Markov chains as \(\mathcal{P} \colon S \rightarrow Distr(S)\).

\section{Extension to Expected Rewards}
\label{app:expectedreward}
We consider expected (un)discounted
rewards~\cite{DBLP:books/wi/Puterman94} with a fixed discount factor \(\gamma \in (0,1]\).
Given an MC \(\D\), a \emph{path} \(\xi\) in \(\D\) is an infinite sequence of states \(s_0 s_1 s_2 \ldots \in S\) where \(s_0=s_I\). We define
\[
    R(\xi)
    =
    \sum_{i=0}^{\infty}\gamma^i R(s_i)
\]
as the discounted reward of a path. We define the \emph{value} of
\(\D\) as
\[
    V(\D):=\mathbb{E}[R(\xi)].
\]
For an MDP \(\M\), we define the \emph{maximal value}
\[
    V^{\max}(\M):=\max_{\pi}V(\M[\pi])
\]
and the \emph{minimal value} \(V^{\min}(\M)\) analogously. We assume
that these values are finite.

These values are characterized by the corresponding Bellman
operators. For a value vector \(x\in\mathbb{R}_{\geq 0}^{S}\), define
\begin{align*}
    \mathcal{B}^{\max}(x)(s)
    &=
    R(s)
    +
    \gamma
    \max_{\alpha\in\Act(s)}
    \sum_{s'\in S}
    \mathcal{P}(s,\alpha,s')x_{s'},\\
    \mathcal{B}^{\min}(x)(s)
    &=
    R(s)
    +
    \gamma
    \min_{\alpha\in\Act(s)}
    \sum_{s'\in S}
    \mathcal{P}(s,\alpha,s')x_{s'}.
\end{align*}
The fixed points of \(\mathcal{B}^{\max}\) and
\(\mathcal{B}^{\min}\), evaluated at \(s_I\), yield
\(V^{\max}(\M)\) and \(V^{\min}(\M)\), respectively. For
\(\gamma<1\), both operators are contractions and their fixed points
are unique. For \(\gamma=1\), the values are given by the least
nonnegative fixed points.
The extension of policy causality to expected rewards is therefore
straightforward. For a partial policy \(\psi\), we apply the same
Bellman operators to the induced MDP \(\M[\psi]\). Consequently, for
a lower-bound specification \(V(\M[\pi])\geq\nu\), condition
\textnormal{SC1} is equivalent to
\[
    V^{\min}(\M[\psi])\geq\nu.
\]
For an upper-bound specification \(V(\M[\pi])\leq\nu\), it is
equivalent to
\[
    V^{\max}(\M[\psi])\leq\nu.
\]
Conditions \textnormal{SC2} and \textnormal{SC3} remain unchanged.
Likewise, the SCM construction and our algorithms require only
replacing the reachability Bellman operator with the reward Bellman
operator above.

\section{Proofs: Policy Causality}

\begin{proof}[Proof of \cref{thm:causeforeverypolicy}]
    Consider the set \[
        X = \{\psi \colon S \rightharpoonup \Act \mid \psi \subseteq \pi,  \psi \text{ satisfies \SCa{} and \SCb}\}
    \]
    Because \(\pi \in X\), we have that \(X\) is nonempty. As \(X\) is finite, we can pick \(\psi' \in X\) such that \(|\psi'| \leq |\psi''|\) for all \(\psi'' \in X\). Then, \(\psi'\) satisfies \SCc{}, as otherwise, it would not have been picked.
\end{proof}

\section{Mapping Policy Cause to Modified AC Definition}
\label{app:pctoac}
\begin{theorem}
\label{thm:weakac}
    Let $\psi$ be a policy cause of $\varphi$ in $\M$ under a
    single policy interpretation of \textnormal{SC3}, and let $\M^{SCM}$ be the associated SCM. 
    Define $D:=\Dom(\psi), \ \vec X:=(A_s)_{s\in D}, \text{ and } \vec x:=(\psi(s))_{s\in D}$.
    Then $\vec X=\vec x$ maps to an actual cause of $\varphi$ according to the modified HP definition.
    By \textnormal{SC2}, $\pi^\star$ can be selected such that $\M[\pi^\star]\not\vDash\varphi.$
    
    Let the action assignment be
    \[
    A_s=
    \begin{cases}
    \psi(s), & s\in D,\\
    \pi^\star(s), & s\in S_?\setminus D.
    \end{cases}
    \]

    \begin{description}
        \item[AC1]
        The action assignment induced is a full extension of $\psi$. 
        Therefore, \textnormal{SC1} gives
        \[
        (\M^{SCM},\vec u)
        \vDash
        (\vec X=\vec x)\land\varphi.
        \]
    
        \item[AC2(a$^m$)]
        Define $ \vec x' :=(\pi^\star(s))_{s\in D}$, $\vec W :=(A_s)_{s\in S_?\setminus D}$, $\vec w^\star :=(\pi^\star(s))_{s\in S_?\setminus D}.$
        The setting $\vec w^\star$ is the actual value of $\vec W$ in $(\M^{SCM},\vec u)$. Moreover, $\vec x'\neq\vec x$; otherwise, $\pi^\star$ would extend $\psi$ would satisfy $\varphi$ by \textnormal{SC1}. 
        The intervention $ [\vec X\leftarrow\vec x', \vec W\leftarrow\vec w^\star]$ induces exactly $\pi^\star$. 
        Therefore,
        \[
        (\M^{SCM},\vec u)
        \vDash
        [\vec X\leftarrow\vec x',
         \vec W\leftarrow\vec w^\star]\neg\varphi.
        \]
    
        \item[AC3]
        Every strict subset $\vec X'\subsetneq\vec X$ corresponds to a strict subpolicy $\psi'\subsetneq\psi$. By the single policy \textnormal{SC3}, no such subpolicy satisfies the preceding conditions under the fixed policy.
        Therefore, no strict subset of $\vec X$ satisfies \textnormal{AC1} and \textnormal{AC2(a$^m$)}, establishing \textnormal{AC3}.
    \end{description}
\end{theorem}

The preceding theorem captures the weaker notion in which a single policy is used for \textnormal{SC3}. 
Our policy causes use a stronger minimality condition that permits the worst-case extension to be reconstructed for each strict subpolicy. This is captured by replacing the \textnormal{AC3} case above with the following modified condition.

\begin{description}
    \item[AC3 (Strong)]
        Let $\psi'\subsetneq\psi$. For $\psi'$, independently select a
        new worst-case extension for $\psi'$ with the notation $\pi^\star_{\psi'}$, using the same
        maximization or minimization criterion as above. 
        By \textnormal{SC3}, $\psi'$ is not sufficient for $\varphi$, so $\pi^\star_{\psi'}$ can be selected such that
        \[
        \M[\pi^\star_{\psi'}]\not\vDash\varphi.
        \]
        Thus, no strict subpolicy of $\psi$ satisfies \textnormal{AC1} and $\mathrm{AC2(a^m)}$ under its corresponding mapping, establishing minimality. 
\end{description}

\section{Proofs: Complexity}

\begin{figure}
\begin{center}
\begin{tikzpicture}[node distance=2.5cm]
    \node[state, initial, initial text=, initial where=left] (s1) at (0, 0) {$s_{0}$};
    \node[state] (e1) at (-2,-1.5) {$e_1$};
    \node[state] (e2) at (-1,-1.5) {$e_2$};
    \node[state] (e3) at (0,-1.5) {$e_3$};
    \node[] (edots) at (1,-1.5) {$\ldots$};
    \node[state] (en) at (2,-1.5) {$e_m$};
    \node[state] (d1) at (-2,-3) {$v_1$};
    \node[state] (d2) at (-1,-3) {$v_2$};
    \node[state] (d3) at (0,-3) {$v_3$};
    \node[] (ddots) at (1,-3) {$\ldots$};
    \node[state] (dn) at (2,-3) {$v_n$};
    \node[state] (good) at (-1, -4.5) {$\good$};
    \node[state] (bad) at (1, -4.5) {$\bad$};
    \node[] (expl) at (2, -2.05) {actions \(\gamma_{j,i}\) from $e_j$ to $v_i$ where $v_i \in e_j$};
    \node[] (expl) at (2, -2.45) {one action $\beta$ from $e_j$ to $\bad$};
    \node[] (moredots) at (0,-4) {$\ldots$};
    \draw (s1) edge[->, bend right=20] node[above] {$\nicefrac{1}{m}$} (e1);
    \draw (s1) edge[->] node[left, bend right=10] {$\nicefrac{1}{m}$} (e2);
    \draw (s1) edge[->] node[right] {$\nicefrac{1}{m}$} (e3);
    \draw (s1) edge[->, bend left=20] node[above] {$\nicefrac{1}{m}$} (en);
    \draw (e1) edge[->] node[left] {$\gamma_{1,1}$} node[right] {$\cdots$} (d1);
    \draw (d1) edge[->] node[left] {$\alpha$} (good);
    \draw (d1) edge[->, bend right=10] node[above] {$\beta$} (bad);
    \draw (dn) edge[->, bend left=10] node[above] {$\alpha$} (good);
    \draw (dn) edge[->] node[left] {$\beta$} (bad);
    \draw (good) edge[->, loop below] node[below] {$1$} (good);
    \draw (bad) edge[->, loop below] node[below] {$1$} (bad);
\end{tikzpicture}
\end{center}
    \caption{Reduction for \cref{thm:npcomplete}. Given specification: \(\Pr(s_0 \vDash \diamond \good) \geq 1\)}
    \label{fig:npcomplete}
\end{figure}

\begin{figure}
\begin{center}
\begin{tikzpicture}[node distance=2.5cm]
    \node[state, initial, initial text=, initial where=left] (s1) at (-3,0) {$s_1$};
    \node[state] (s2) at (-1,0) {$s_2$};
    \node[] (sdots) at (0,0) {$\ldots$};
    \node[state] (sn) at (1,0) {$s_m$};
    \node[state] (good2) at (2,0) {$\good$};
    \node[] (gdots) at (-2,-.5) {$\ldots$};
    \node[] (kdots) at (1,-.5) {$\ldots$};
    \node[] (expl) at (1.3, -2.25) {prob \(\nicefrac{1}{2}\) from $e_j$ to $v_i$ where $v_i \in e_j$};
    \node[state] (e1) at (-2,-1.5) {$e_1$};
    \node[state] (e2) at (-1,-1.5) {$e_2$};
    \node[state] (e3) at (0,-1.5) {$e_3$};
    \node[] (edots) at (1,-1.5) {$\ldots$};
    \node[state] (en) at (2,-1.5) {$e_m$};
    \node[state] (d1) at (-2,-3) {$v_1$};
    \node[state] (d2) at (-1,-3) {$v_2$};
    \node[state] (d3) at (0,-3) {$v_3$};
    \node[] (ddots) at (1,-3) {$\ldots$};
    \node[state] (dn) at (2,-3) {$v_n$};
    \node[state] (good) at (-1, -4.5) {$\good$};
    \node[state] (bad) at (1, -4.5) {$\bad$};
    \draw[] (s1) edge[->, prettyred] node[above] {$\alpha_n$} (s2);
    \draw[] (s2) edge[->, prettyred] node[above] {$\alpha_n$} (sdots);
    \draw[] (sdots) edge[->, prettyred] node[above] {$\alpha_n$} (sn);
    \draw[] (sn) edge[->, prettyred] node[above] {$\alpha_n$} (good2);
    \draw (s1) edge[->, bend right=20] node[left] {$\beta_{e_1}$} (e1);
    \draw (s1) edge[->] node[above, bend left=10] {$\beta_{e_m}$} (en);
    \draw (s2) edge[->, bend left=10] node[right] {$\beta_{e_1}$} (e1);
    \draw (s2) edge[->] node[above] {$\beta_{e_m}$} (en);
    \draw (sn) edge[->] node[right] {$\beta_{e_m}$} (en);
    \draw (e1) edge[->] node[left] {$\nicefrac{1}{2}$} node[right] {$\cdots$} (d1);
    \draw (d1) edge[->, prettyred] node[left] {$\alpha$} (good);
    \draw (d1) edge[->, bend right=10] node[above] {$\beta$} (bad);
    \draw (dn) edge[->, prettyred, bend left=10] node[above] {$\alpha$} (good);
    \draw (dn) edge[->] node[left] {$\beta$} (bad);
    \draw (good) edge[->, loop below] node[below] {$1$} (good);
        \draw (good2) edge[->, loop right] node[right] {$1$} (good2);
    \draw (bad) edge[->, loop below] node[below] {$1$} (bad);
\end{tikzpicture}
\end{center}
    \caption{Reduction for \cref{thm:npcomplete2}. Given policy highlighted in red. Given specification: \(\Pr(s_1 \vDash \diamond \good) \geq \nicefrac{1}{2}\)}
    \label{fig:npcompletered}
\end{figure}

\begin{proof}[Proof of \cref{thm:npcomplete}]
The decision variant of Smallest Cause asks:
Given an MDP \(\mathcal{M}\), a specification \(\varphi\), and an integer \(l \in \mathbb{N}_{\geq 1}\), is there a set \(Z \subseteq S\) and a cause \(\psi: Z \rightarrow Act\) of \(\varphi\) in \(\mathcal{M}\) such that \(|Z| \leq l\)?

\emph{Containment in NP.}
One can check a cause in polynomial time: \SCa{} and \SCb{} require one linear program solve, and \SCc{} requires showing that sufficiency fails if any element is removed, which requires \(|Z|\) evaluation calls.

\emph{NP-hardness.}
We give a reduction from vertex cover.
Vertex cover asks:
Given a graph \(G = (V, E)\) with vertices \(V = \{v_1, \ldots, v_n\}\) and edges \(E = \{e_1, \ldots, e_m\}\), and a bound \(x\), is there a set \(\mathcal{I} \subseteq V\) with \(|\mathcal{I}| \leq x\) such that every edge \(e_i \in E\) has at least one endpoint in \(\mathcal{I}\)?
We may assume that \(m\geq1\).
Given an instance of vertex cover, construct an MDP \(\M = (S, s_0, \Act, \mathcal{P})\) as follows (see \cref{fig:npcomplete}):
\begin{itemize}
    \item \(S \coloneq \{s_0, \good, \bad\} \cup E \cup V\),
    \item $\Act = \{\alpha,\beta\}\cup\{\gamma_{j,i}\mid 1\le j\le m,\ 1\le i\le n,\ v_i\in e_j\}$.
    \item \(\mathcal{P}(s_0, \alpha, e_j) \coloneq \nicefrac{1}{m}\) for all \(1 \leq j \leq m\),
    \item \(\mathcal{P}(e_j, \gamma_{j,i}, v_i) \coloneq 1\) for all \(1 \leq i \leq n, 1 \leq j \leq m\) s.t. \(v_i \in e_j\),
    \item \(\mathcal{P}(e_j, \beta, \bad) \coloneq 1\) for all \(1 \leq j \leq m\),
    \item \(\mathcal{P}(v_i, \alpha, \good) \coloneq 1\) for all \(1 \leq i \leq n\),
    \item \(\mathcal{P}(v_i, \beta, \bad) \coloneq 1\) for all \(1 \leq i \leq n\),
    \item
    \(\mathcal{P}(\good,\alpha,\good)
    =\mathcal{P}(\bad,\alpha,\bad)\coloneq1\),
    \item \(\mathcal{P}(\cdot,\cdot,\cdot)\coloneq0 \) in all other cases where an action is defined.
\end{itemize}

This MDP is illustrated in \cref{fig:npcomplete}. Let \(\varphi \coloneq \Pr(s_0 \vDash \diamond \good) \geq 1\). (In particular, this shows that this problem is NP-complete even if the specification is almost-sure reachability).
The construction can be computed in polynomial time.
We claim that there exists an \(\mathcal{I}\) with \(|\mathcal{I}| \leq x\) if and only if there exists a policy cause \(\psi: Z \rightarrow \Act\) of \(\varphi\) in \(\mathcal{M}\) such that \(|Z| \leq m + x\).

\enquote{\(\Rightarrow\)}:
Let \(\mathcal{I}\) be a vertex cover with \(|\mathcal{I}| \leq x\).
W.l.o.g, assume that \(\mathcal{I}\) is a locally minimal vertex cover (otherwise, pick a locally minimal subset).
Note that for each edge \(e_j\), there exists a vertex \(v_i\) such that \(v_i \in \mathcal{I}\) and \(v_i \in e_j\); denote the index of the first such vertex as \(p(e_j)\).
Let \(Z \coloneq \{e_j \mid 1 \leq j \leq m\} \cup \{v_i \mid v_i \in \mathcal{I}\}\).
Let \(\psi: Z \rightarrow \Act\) be defined as follows: \(\psi(e_j) \coloneq \gamma_{j,p(e_j)}\) for all \(1 \leq j \leq m\), and \(\psi(v_i) = \alpha\) if \(v_i \in \mathcal{I}\).
We have \(|\psi| = |Z| = m + |\mathcal{I}| \leq m + x\).
We claim that \(\psi\) is a policy cause in \(\mathcal{M}\).
(SC1): Under all policies \(\pi \supseteq \psi\), the goal is reached with probability one as the value for each \(e_j\)-state is one. (SC2): For example, one counterfactual policy sets the action at \(e_1\) to \(\beta\). (SC3): The actions at \(e_j\) cannot be removed as the reachability probability at \(s_0\) would drop by \(\nicefrac{1}{m}\), and the actions at the \(v_i\) cannot be removed by minimality of the vertex cover~\(\mathcal{I}\).
\enquote{\(\Leftarrow\)}:
Let \(\psi: Z \rightarrow \Act\) be a policy cause in \(\mathcal{M}\) such that \(|Z| \leq m + x\).
Each \(e_j\) must be in \(Z\), as otherwise the adversary selects \(\beta\) at \(e_j\), reaching \(\bad\) with probability \(\nicefrac{1}{m}\) and violating SC1.
Moreover, \(\psi(e_j)\) cannot be \(\beta\), so \(\psi(e_j) = \gamma_{j,i}\) for some \(v_i \in e_j\).
Each such \(v_i\) must also be in \(Z\) with \(\psi(v_i) = \alpha\), as otherwise the adversary selects \(\beta\) at \(v_i\), again reducing the reachability probability by \(\nicefrac{1}{m}\).
Let \(\mathcal{I} = \{v_i \mid v_i \in Z\}\). Since every edge \(e_j\) is routed to some \(v_i \in e_j\), \(\mathcal{I}\) is a vertex cover. As all \(m\) edge-states are in \(Z\), we have \(|\mathcal{I}| \leq |Z| - m \leq x\).
\end{proof}

\begin{proof}[Proof of \cref{thm:npcomplete2}]
The associated decision problem asks:
Given an MDP \(\M\), a specification \(\varphi\), a full policy
\(\pi\) such that \(\M[\pi]\models\varphi\), and an integer
\(l\in\mathbb{N}_{\geq 1}\), is there a cause
\(\psi:Z\rightarrow\Act\) of \(\varphi\) in \(\M\) such that
\(\psi\subseteq\pi\) and \(|Z|\leq l\)?

\emph{Containment in NP.}
One can check a cause in polynomial time: \SCa{} and \SCb{} require one linear program solve, and \SCc{} requires showing that sufficiency fails if any element is removed, which requires \(|Z|\) evaluation calls.

\emph{NP-hardness.}
We give a reduction from vertex cover. Let \(G=(V,E)\), where \(V=\{v_1,\ldots,v_n\}\) and \(E=\{e_1,\ldots,e_m\}\), and let \(x\) be the given bound. We may assume that \(m\geq1\). Construct an MDP \(\M=(S,s_1,\Act,\mathcal{P})\) as follows (see \cref{fig:npcompletered}):
\begin{itemize}
    \item
    \(S\coloneq
    \{s_1,\ldots,s_{m},\good,\bad\}\cup E\cup V\),
    \item
    \(\Act\coloneq
    \{\alpha_n,\alpha,\beta,\gamma\}
    \cup\{\beta_{e_j}\mid 1\leq j\leq m\}\),
    \item
    \(\mathcal{P}(s_i,\alpha_n,s_{i+1})\coloneq1\)
    for all \(1\leq i<m\),
    \item
    \(\mathcal{P}(s_{m},\alpha_n,\good)\coloneq1\),
    \item
    \(\mathcal{P}(s_i,\beta_{e_j},e_j)\coloneq1\)
    for all \(1\leq i \leq m\) and \(1\leq j\leq m\),
    \item
    \(\mathcal{P}(e_j,\gamma,v_i)\coloneq\nicefrac{1}{2}\)
    for every \(v_i\in e_j\),
    \item
    \(\mathcal{P}(v_i,\alpha,\good)\coloneq1\)
    for all \(1\leq i\leq n\),
    \item
    \(\mathcal{P}(v_i,\beta,\bad)\coloneq1\)
    for all \(1\leq i\leq n\),
    \item
    \(\mathcal{P}(\good,\alpha,\good)
    =\mathcal{P}(\bad,\alpha,\bad)\coloneq1\),
    \item
    \(\mathcal{P}(\cdot,\cdot,\cdot)\coloneq0\)
    in all other cases where an action is defined.
\end{itemize}

Let \(\pi\) select \(\alpha_n\) at every \(s_i\), \(\gamma\) at every \(e_j\), and \(\alpha\) at every \(v_i\), \(\good\), and \(\bad\). Let
\[
    \varphi\coloneq
    \Pr(s_1\vDash\diamond\good)\geq\nicefrac{1}{2}.
\]
Under \(\pi\), the chain \(s_1,\ldots,s_{m}\) reaches \(\good\) with probability one. Thus, \(\M[\pi]\models\varphi\). The construction can be computed in polynomial time.

We claim that \(G\) has a vertex cover \(\mathcal{I}\) with
\(|\mathcal{I}|\leq x\) if and only if there exists a policy cause
\(\psi\subseteq\pi\) of \(\varphi\) in \(\M\) such that
\(|\psi|\leq x\).

\enquote{\(\Rightarrow\)}:
Let \(\mathcal{I}\) be a vertex cover with \(|\mathcal{I}|\leq x\). W.l.o.g., assume that \(\mathcal{I}\) is a locally minimal vertex cover. Let \(Z\coloneq\mathcal{I}\), and define \(\psi:Z\rightarrow\Act\) by \(\psi(v_i)\coloneq\alpha\) for every \(v_i\in\mathcal{I}\). Clearly, \(\psi\subseteq\pi\) and
\(
    |\psi|=|\mathcal{I}|\leq x.
\) We show that \(\psi\) is a policy cause in \(\M\).

(SC1):
Consider any full policy \(\widehat{\pi}\supseteq\psi\). Starting from \(s_1\), either \(\widehat{\pi}\) selects \(\alpha_n\) at every visited \(s_i\), in which case \(\good\) is reached with probability one, or it selects some \(\beta_{e_j}\) and reaches \(e_j\). Because \(\mathcal{I}\) is a vertex cover, \(e_j\) has an endpoint \(v_i\in\mathcal{I}\). The probability of reaching \(v_i\) from \(e_j\) is \(\nicefrac{1}{2}\), and \(\widehat{\pi}(v_i)=\psi(v_i)=\alpha\). Consequently, \(
    \Pr_{\M[\widehat{\pi}]}
    (s_1\vDash\diamond\good)\geq\nicefrac{1}{2},
\) and thus \(\M[\widehat{\pi}]\models\varphi\).

(SC2):
Choose any \(v_i\in\mathcal{I}\). By local minimality of \(\mathcal{I}\), there exists an edge \(e_j\) such that \(e_j\cap\mathcal{I}=\{v_i\}.\) Let \(\pi'\) select \(\beta_{e_j}\) at \(s_1\), select \(\beta\) at both endpoints of \(e_j\), and otherwise agree with \(\pi\). Then \(\psi\nsubseteq\pi'\), because \(\pi'(v_i)=\beta\neq\alpha=\psi(v_i)\), and \(
    \Pr_{\M[\pi']}(s_1\vDash\diamond\good)=0.
\) Thus, \(\M[\pi']\not\models\varphi\).

(SC3):
Consider any \(v_i\in\mathcal{I}\). Again, local minimality gives an edge \(e_j\) such that \(e_j\cap\mathcal{I}=\{v_i\}\). After removing \((v_i,\alpha)\) from \(\psi\), a completion can select \(\beta_{e_j}\) at \(s_1\), select \(\beta\) at both endpoints of \(e_j\), and otherwise agree with \(\pi\). This completion reaches \(\good\) with probability zero, so sufficiency fails. Therefore, no strict subset of \(\psi\) is a cause.

\enquote{\(\Leftarrow\)}:
Let \(\psi:Z\rightarrow\Act\) be a policy cause of \(\varphi\) in
\(\M\) such that \(\psi\subseteq\pi\) and \(|Z|\leq x\).

First, suppose that there exists some \(s_h\notin Z\). Let
\(
    \mathcal{I}\coloneq Z\cap V.
\)
Because \(\psi\subseteq\pi\), we have \(\psi(v_i)=\alpha\) for every \(v_i\in\mathcal{I}\). We claim that \(\mathcal{I}\) is a vertex cover. Suppose otherwise, and let \(e_j\) be an edge such that \(e_j\cap\mathcal{I}=\emptyset\). Construct a completion \(\widehat{\pi}\supseteq\psi\) that selects \(\alpha_n\) at \(s_1,\ldots,s_{h-1}\), selects \(\beta_{e_j}\) at \(s_h\), selects \(\beta\) at both endpoints of \(e_j\), and otherwise agrees with \(\pi\). This completion satisfies
\(
    \Pr_{\M[\widehat{\pi}]}
    (s_1\vDash\diamond\good)=0,
\)
contradicting \SCa{}. Thus, \(\mathcal{I}\) is a vertex cover, and
\(
    |\mathcal{I}|\leq|Z|\leq x.
\)

It remains to consider the case in which \(\{s_1,\ldots,s_{m}\}\subseteq Z\). Then
\(
    m\leq|Z|\leq x.
\)
Selecting one arbitrary endpoint from every edge produces a vertex cover of size at most \(m\), and therefore of size at most \(x\). Thus, \(G\) has a vertex cover of size at most \(x\) in either case.
\end{proof}

\section{MILP}
\label{sec:milpproofs}

\subsection{Instantiated MILP for example}
\label{sec:instantiatedmilp}
\begin{rnexample}
    Consider \cref{fig:commute} and
    \(\varphi=\Pr(s_0 \vDash \diamond\bad)\leq\nicefrac{1}{2}\).
    Let \(W\coloneqq\{s_{\sunny},s_{\cloudy},s_{\rain}\}\) denote the weather states.
    The instantiated MILP is:
\begin{align}
\mathrm{minimize}\quad
    & \sum_{s\in W} z_s
    \\
\text{subject to}\quad
    & x_{s_0}\leq\nicefrac{1}{2},
    \\
    & x_{\good}=0,
      \qquad x_{\bad}=1,
    \\
    & x_{s_0}\geq
      \nicefrac{1}{2}x_{s_{\sunny}}
      +\nicefrac{1}{3}x_{s_{\cloudy}}
      +\nicefrac{1}{6}x_{s_{\rain}},
    \\
    & y_{s,\bike}+y_{s,\bus}=z_s
    && s\in W,
    \\
    & x_s\geq -z_s+y_{s,\bike}
    && s\in W,
    \\
    & x_s\geq 1-z_s+y_{s,\bus}
    && s\in W.
\end{align}
    At every state \(s \in \{s_{\sunny}, s_{\cloudy}, s_{\rain}\}\), leaving the action open by setting \(z_s=0\) allows the adversary to choose \(\bus\) and \cref{c5} forces \(x_s=1\).
    The MILP can fix \(\bike\) at \(s\) by setting \(z_s=y_{s,\bike}=1\), and then set \(x_s=0\). As \(x_{s_0} \geq \nicefrac{1}{2}x_{s_{\sunny}}+\nicefrac{1}{3}x_{s_{\cloudy}}+\nicefrac{1}{6}x_{s_{\rain}}\) and \(x_{s_0} \leq \nicefrac{1}{2}\), the MILP selects a minimum-cardinality set of weather states whose probabilities sum to \(\geq \nicefrac{1}{2}\). An optimal solution is to fix \(\bike\) only at \(s_{\sunny}\), yielding \(\psi=\{(s_{\sunny},\bike)\}\).
\end{rnexample}

\subsection{MILPs for other specifications}

We will show the MILP for the specification \(\varphi = \mathrm{ER}(s_0 \vDash \diamond \good) \geq \nu\), which is the most general case. The other cases can be derived from this. We assume that the maximal expected reward is finite and \SCb{} is satisfied. Upper bounds on expected reward and lower bounds of reachability probabilities are special cases. Set \[
    M \coloneq
    \max_{s\in S}\;
    \textrm{ER}_{\mathcal M}^{\max}
    (s \vDash \varphi).
\]
We introduce an variable \(x_s \in [0,M] \subseteq \mathbb{R}\) for $s \in S$, representing the bound on the minimum expected reward to reach \(\good\) with the cause fixed. Moreover, for all state-action pairs \((s, a) \in S_? \times \Act\), we introduce integer variables \(z_s \in \{0,1\}\) and \(y_{s,\alpha} \in \{0,1\}\).
A pair $s,\alpha$ is in the cause, iff $z_s =1$ and \(y_{s, \alpha}=1\). The constraints are:

\begin{align}
& \mathrm{minimize} \quad \sum_{s \in S_?} z_s\quad \text{ s.t.\ } \tag{1} \label{d1} \\
& x_{s_0} \geq \nu,  \tag{2} \label{d2}  \\
& x_s = 0 & & s =\good, \tag{3}\label{d4}\\
& \sum_{\alpha \in \Act(s)} y_{s,\alpha} = z_s  & & s \neq \good, \; \tag{4} \label{d3} \\
&  x_s {\leq} \sum_{s' \in S} P(s, \alpha, s') x_{s'} + R(s) \\&  + M(z_s - y_{s,\alpha})  & &  s {\in} S_?, \alpha {\in} \Act(s). 
\tag{5} \label{d5}
\end{align}
In the presence of nontrivial ECs, the Bellman operator may have multiple fixed points, and thus the solution to the above MILP may be spurious. We add additional constraints ensuring that \(x_s\) witnesses the least fixed point. Let \(\mathcal{C}\) be the set of nontrivial maximal ECs (MECs) in \(\mathcal{M}\) with zero immediate reward, which can be obtained by standard graph analysis.
Let \(\mathrm{succ}_C(\hat{s}) \coloneq \{ s' \in C \mid \exists (\hat{s}, \alpha) \in C\text{ s.t. } \mathcal{P}(\hat{s},\alpha,s')>0\}\).
For all states \((s, \cdot) \in C\), we introduce variables \(r_s \in [0, |C|]\). We additionally introduce variables \(u_{s, s'} \in \{0,1\}\) for all \(s \in S\) and \(s' \in \mathrm{succ}_C(s)\).
We add the following constraints for all \((s,\alpha) \in C\):
\begin{gather}
    \sum_{\substack{s' \in C\\\mathcal{P}(s, \alpha, s')>0}} M \cdot u_{s,s'} \geq x_s - M(z_s - y_{s,\alpha}), \tag{6} \label{d6} \\
    r_{s'} \leq r_s {-} 1 {+} (|C|{+}1)(1{-}{u_{s,s'}})
    \text{ for all } s' \in \mathrm{succ}_C(s).
    \tag{7} \label{d7}
\end{gather}
Intuitively, this ensures we leave each MEC at some exit.

\begin{proof}[Proof of \cref{thm:milp}]
    \emph{Correctness.}
    Let \((x, z, y, r, u)\) be a feasible solution to the MILP such that \(\sum_{s \in S_?} z_s\) is minimal.
    We assume that a counterfactual policy to the given threshold exists, as otherwise, there is no cause.
    Define \(Z \coloneq \{s \in S \mid z_s=1\}\) and \(\psi: Z\rightarrow S\) as \(\psi(s) \coloneq \{\alpha \in \Act \mid y_{s,\alpha}=1\}\). The latter is well-defined because of \cref{c3}. \textbf{(SC1)} We first claim that at each state \(s \in S\), we have \(x_s \leq \ER^{\min}_{\mathcal{M}[\psi]}(s \vDash \diamond T)\). Let \(\mathcal{B}^{\min}\) be the minimizing Bellman operator over \(\mathcal{M}[\psi]\).
    By \cref{d4,d5}, we have \(x \leq \mathcal{B}^{\min}(x)\).
    In the absence of MECs, this already shows our statement by monotonicity of the Bellman operator as the fixed point of the Bellman operator is unique.
    In the presence of MECs, suppose that \(x_s > \ER^{\min}_{\mathcal{M}[\psi]}(s \vDash \diamond T)\) for some \(s \in S\). By a maximality inheritance argument, there must be some MEC \(C \subseteq S\) with \(s \in C\) such that \(x_s > \ER^{\min}_{\mathcal{M}[\psi]}(s \vDash \diamond T)\) for all \(s \in C\) that is closed under actions in \(\mathcal{M}[\psi]\). That is, for every \(s \in C\), there exists an action in \(\mathcal{M}[\psi]\) remaining in \(C\) By \cref{d6} and the previously established closure of \(C\) under some action in \(\mathcal{M}[\psi]\), there must be a cycle \(s'_1, \ldots, s'_n, s'_1 \in C\) such that \(u_{s'_i,s'_{i+1}} = 1\) for all \(1 \leq i \leq n\). Instantiating \cref{d7} on this cycle yields \(r_{s_1} \leq r_{s_1} - n\) \(\implies\) Contradiction.
    We thus have \(\nu \leq x_{s_0} \leq \Pr^{\min}_{\mathcal{M}[\psi]}(s_0 \vDash \diamond T)\).
    \textbf{(SC2)} holds by the assumption that a counterfactual 
    exists, which must differ in some state-action pair from \(\psi\) because of \textbf{(SC1)}.
    \textbf{(SC3)} holds by global minimality of the cause size and completeness.
    \(\psi\) is a smallest cause because of the minimization.

    \emph{Completeness.}
    Let \(\psi: Z \rightarrow S\) be a smallest policy cause such that \(|Z| \leq k\).
    One can construct a corresponding solution of the MILP as follows. For all, \(s \in S\):
    \begin{itemize}
        \item \(z_s = \begin{cases}
            1 &\text{if } s \in Z, \\ 0 &\text{otherwise}
        \end{cases}\),
        \item \(y_{s,\alpha} = \begin{cases} 1 &\text{if } \psi(s)=\alpha, \\ 0 &\text{otherwise} \end{cases}\),
        \item
        \(x_s = \ER^{\min}_{\M[\psi]}(s \vDash \varphi)
        \).
    \end{itemize}
    As the \(x_s\) are set to the least fixed point of the Bellman operator, one can then construct a correct assignment of \(r\) and \(u\).
\end{proof}

\section{Anytime Algorithm}
\label{app:anytime}
\begin{algorithm}[t]
\caption{QuickXPlain Minimizer for Causes}
\label{alg:quickxplain}
\begin{algorithmic}[1]
\Function{FindCause}{$\pi, {\prec}$}
    \State \Return \Call{QuickXPlain}{$\emptyset,\emptyset,\pi,\prec$}
\EndFunction
\Function{QuickXPlain}{$\Delta,\sigma,\chi,{\prec}$}
    \State \textbf{if} $\Delta \neq \emptyset$ and $\M[\sigma] \vDash \varphi$ \textbf{then return} $\emptyset$
    \State \textbf{if} $|\chi| = 1$ \textbf{then return} $\chi$
    \State Sort $\chi$ by $\prec$;
     $\chi_1 \gets \{x_1, \ldots, x_{\lfloor|\chi|/2\rfloor}\}$;
       $\chi_2 \gets \chi \setminus \chi_1$
    \State $\rho_2 \gets$ \Call{QuickXPlain}{$\chi_1,
           \sigma \cup \chi_1,\chi_2,\prec$}
    \State $\rho_1 \gets$ \Call{QuickXPlain}{$\rho_2,
           \sigma \cup \rho_2,\chi_1,\prec$}
    \State \Return $\rho_1 \cup \rho_2$
\EndFunction
\end{algorithmic}
\end{algorithm}

\begin{figure*}[!ht]
  \centering
  \captionsetup[subfigure]{skip=0pt,font=footnotesize}
  \definecolor{plotblue}{HTML}{4E79A7}
  \definecolor{plotorange}{HTML}{F28E2B}
  \definecolor{plotred}{HTML}{E15759}
  \definecolor{plotteal}{HTML}{76B7B2}
  \definecolor{plotgreen}{HTML}{59A14F}
  \definecolor{plotyellow}{HTML}{A67C00}
  \definecolor{plotpurple}{HTML}{B07AA1}
  \definecolor{plotpink}{HTML}{FF9DA7}
  \definecolor{plotbrown}{HTML}{9C755F}
  \definecolor{plotgray}{HTML}{BAB0AC}
  \begingroup
  \tiny
  \resizebox{\linewidth}{!}{\textbf{Benchmark:} \tikz[baseline=-0.55ex]\draw[draw=plotblue, fill=white, line width=0.6pt] (0,0) circle (1.5pt);\,evade\quad \tikz[baseline=-0.55ex]\draw[draw=plotteal, fill=white, line width=0.6pt] (0,0) circle (1.5pt);\,firewire\quad \tikz[baseline=-0.55ex]\draw[draw=plotgreen, fill=white, line width=0.6pt] (0,0) circle (1.5pt);\,icu-sepsis\quad \tikz[baseline=-0.55ex]\draw[draw=plotbrown, fill=white, line width=0.6pt] (0,0) circle (1.5pt);\,loan\quad \tikz[baseline=-0.55ex]\draw[draw=plotpurple, fill=white, line width=0.6pt] (0,0) circle (1.5pt);\,lunar\quad \tikz[baseline=-0.55ex]\draw[draw=plotorange, fill=white, line width=0.6pt] (0,0) circle (1.5pt);\,pacman\quad \tikz[baseline=-0.55ex]\draw[draw=plotred, fill=white, line width=0.6pt] (0,0) circle (1.5pt);\,refuel\quad \tikz[baseline=-0.55ex]\draw[draw=plotyellow, fill=white, line width=0.6pt] (0,0) circle (1.5pt);\,rocks\quad \tikz[baseline=-0.55ex]\draw[draw=plotpink, fill=white, line width=0.6pt] (0,0) circle (1.5pt);\,wlan\qquad \textbf{Percentile:} \tikz[baseline=-0.55ex]\draw[draw=black, fill=white, line width=0.6pt] (0,0) circle (1.5pt);\,0.8\quad \tikz[baseline=-0.55ex]\draw[draw=black, fill=white, line width=0.6pt] (-1.5pt,-1.5pt) rectangle (1.5pt,1.5pt);\,0.95\quad \tikz[baseline=-0.55ex]\draw[draw=black, fill=white, line width=0.6pt] (90:1.5pt) -- (210:1.5pt) -- (330:1.5pt) -- cycle;\,0.99}
  \endgroup
  \par\vspace{-0.5ex}
  \begin{subfigure}[t]{0.4\textwidth}
    \centering
    \begin{tikzpicture}
    \begin{axis}[
      width=1.05\linewidth,
      height=0.725\linewidth,
      xmin=0.5, xmax=78.5,
      ymin=-5.5, ymax=2.5,
      xtick=\empty,
      ytick={-5,-4,-3,-2,-1,0,1,2},
      yticklabels={NR,16x,8x,4x,2x,same,2x,NR},
      xlabel={benchmarks},
      label style={font=\tiny}, xlabel near ticks,
      xlabel style={font=\tiny, yshift=1ex},
      tick label style={font=\tiny},
      yticklabel style={font=\tiny, align=right},
      axis lines=left, clip mode=individual,
    ]
    \addplot[gray, forget plot] coordinates {(0.5,0) (78.5,0)};
    \addplot[gray, dashed, forget plot] coordinates {(0.5,2) (78.5,2)};
    \addplot[gray, dashed, forget plot] coordinates {(0.5,-5) (78.5,-5)};
    \addplot[only marks, mark=o, draw=plotblue, fill=white, line width=0.6pt, mark size=1.5pt, forget plot] coordinates {(1,-0) (4,-0.0029174834) (7,-0.00066042347) (10,-5)};
    \addplot[only marks, mark=x, draw=plotblue, line width=0.9pt, mark size=1.5pt, forget plot] coordinates {(13,0)};
    \addplot[only marks, mark=square, draw=plotblue, fill=white, line width=0.6pt, mark size=1.5pt, forget plot] coordinates {(2,-0) (5,-0.011564752) (8,-0.0013127344) (11,-5)};
    \addplot[only marks, mark=x, draw=plotblue, line width=0.9pt, mark size=1.5pt, forget plot] coordinates {(14,0)};
    \addplot[only marks, mark=triangle, draw=plotblue, fill=white, line width=0.6pt, mark size=1.5pt, forget plot] coordinates {(3,-0) (6,-0.0086475486) (9,-5)};
    \addplot[only marks, mark=x, draw=plotblue, line width=0.9pt, mark size=1.5pt, forget plot] coordinates {(12,0) (15,0)};
    \addplot[only marks, mark=o, draw=plotteal, fill=white, line width=0.6pt, mark size=1.5pt, forget plot] coordinates {(16,-0)};
    \addplot[only marks, mark=square, draw=plotteal, fill=white, line width=0.6pt, mark size=1.5pt, forget plot] coordinates {(17,-0)};
    \addplot[only marks, mark=triangle, draw=plotteal, fill=white, line width=0.6pt, mark size=1.5pt, forget plot] coordinates {(18,-0)};
    \addplot[only marks, mark=o, draw=plotgreen, fill=white, line width=0.6pt, mark size=1.5pt, forget plot] coordinates {(19,-0)};
    \addplot[only marks, mark=square, draw=plotgreen, fill=white, line width=0.6pt, mark size=1.5pt, forget plot] coordinates {(20,-0)};
    \addplot[only marks, mark=triangle, draw=plotgreen, fill=white, line width=0.6pt, mark size=1.5pt, forget plot] coordinates {(21,-0)};
    \addplot[only marks, mark=o, draw=plotbrown, fill=white, line width=0.6pt, mark size=1.5pt, forget plot] coordinates {(22,-0) (25,-0)};
    \addplot[only marks, mark=square, draw=plotbrown, fill=white, line width=0.6pt, mark size=1.5pt, forget plot] coordinates {(23,-0) (26,-0)};
    \addplot[only marks, mark=triangle, draw=plotbrown, fill=white, line width=0.6pt, mark size=1.5pt, forget plot] coordinates {(24,-0) (27,-0.1069152)};
    \addplot[only marks, mark=o, draw=plotpurple, fill=white, line width=0.6pt, mark size=1.5pt, forget plot] coordinates {(28,-0)};
    \addplot[only marks, mark=square, draw=plotpurple, fill=white, line width=0.6pt, mark size=1.5pt, forget plot] coordinates {(29,-0.28950662)};
    \addplot[only marks, mark=triangle, draw=plotpurple, fill=white, line width=0.6pt, mark size=1.5pt, forget plot] coordinates {(30,-0)};
    \addplot[only marks, mark=o, draw=plotorange, fill=white, line width=0.6pt, mark size=1.5pt, forget plot] coordinates {(31,-0) (34,-0.73696559) (37,-0) (40,-3.0238467)};
    \addplot[only marks, mark=x, draw=plotorange, line width=0.9pt, mark size=1.5pt, forget plot] coordinates {(43,0)};
    \addplot[only marks, mark=square, draw=plotorange, fill=white, line width=0.6pt, mark size=1.5pt, forget plot] coordinates {(32,-0) (35,-0) (38,-0) (41,-1.3719688)};
    \addplot[only marks, mark=x, draw=plotorange, line width=0.9pt, mark size=1.5pt, forget plot] coordinates {(44,0)};
    \addplot[only marks, mark=triangle, draw=plotorange, fill=white, line width=0.6pt, mark size=1.5pt, forget plot] coordinates {(33,-0) (36,-0) (39,-0) (42,-1.2756344)};
    \addplot[only marks, mark=x, draw=plotorange, line width=0.9pt, mark size=1.5pt, forget plot] coordinates {(45,0)};
    \addplot[only marks, mark=o, draw=plotred, fill=white, line width=0.6pt, mark size=1.5pt, forget plot] coordinates {(46,-0.142019) (49,0.046542586) (52,-0.016582884) (55,-0.046152596) (58,-0.023903187)};
    \addplot[only marks, mark=square, draw=plotred, fill=white, line width=0.6pt, mark size=1.5pt, forget plot] coordinates {(47,0.093109404) (50,-0.011404763) (53,0.0081278809) (56,-0.019869106) (59,-0.034269902)};
    \addplot[only marks, mark=triangle, draw=plotred, fill=white, line width=0.6pt, mark size=1.5pt, forget plot] coordinates {(48,-0) (51,-0.011140558) (54,-0.0079927908) (57,-0.037022131) (60,-0.027189404)};
    \addplot[only marks, mark=o, draw=plotyellow, fill=white, line width=0.6pt, mark size=1.5pt, forget plot] coordinates {(61,-0) (64,-0.19481618) (67,-0.19195131) (70,-0.2081505) (73,-0.13806995)};
    \addplot[only marks, mark=square, draw=plotyellow, fill=white, line width=0.6pt, mark size=1.5pt, forget plot] coordinates {(62,-0) (65,-0.18286406) (68,-0.47792521) (71,-5)};
    \addplot[only marks, mark=x, draw=plotyellow, line width=0.9pt, mark size=1.5pt, forget plot] coordinates {(74,0)};
    \addplot[only marks, mark=triangle, draw=plotyellow, fill=white, line width=0.6pt, mark size=1.5pt, forget plot] coordinates {(63,-0.13750352) (66,-0.17136842) (69,-0.47792521) (72,-5)};
    \addplot[only marks, mark=x, draw=plotyellow, line width=0.9pt, mark size=1.5pt, forget plot] coordinates {(75,0)};
    \addplot[only marks, mark=o, draw=plotpink, fill=white, line width=0.6pt, mark size=1.5pt, forget plot] coordinates {(76,-0)};
    \addplot[only marks, mark=square, draw=plotpink, fill=white, line width=0.6pt, mark size=1.5pt, forget plot] coordinates {(77,-0)};
    \addplot[only marks, mark=triangle, draw=plotpink, fill=white, line width=0.6pt, mark size=1.5pt, forget plot] coordinates {(78,-0)};
    \node[text=gray, font=\tiny, inner sep=0.5pt, anchor=north west, yshift=-0.5pt] at (axis cs:2.84,2) {\textsc{Anytime} \textsc{Default} better};
    \node[text=gray, font=\tiny, inner sep=0.5pt, anchor=south west, yshift=0.5pt] at (axis cs:2.84,-5) {\textsc{Anytime} \textsc{Virtual-Best} better};
    \end{axis}
    \end{tikzpicture}
    \caption{\mbox{\textsc{Anytime}: \textsc{Default} vs. \textsc{Virtual-Best} (60s)}}
    \label{fig:progress-anytime-all-vs-anytime-best-60s}
  \end{subfigure}%
  \begin{subfigure}[t]{0.4\textwidth}
    \centering
    \begin{tikzpicture}
    \begin{axis}[
      width=1.05\linewidth,
      height=0.725\linewidth,
      xmin=0.5, xmax=78.5,
      ymin=-3.5, ymax=2.5,
      xtick=\empty,
      ytick={-3,-2,-1,0,1,2},
      yticklabels={NR,4x,2x,same,2x,NR},
      xlabel={benchmarks},
      label style={font=\tiny}, xlabel near ticks,
      xlabel style={font=\tiny, yshift=1ex},
      tick label style={font=\tiny},
      yticklabel style={font=\tiny, align=right},
      axis lines=left, clip mode=individual,
    ]
    \addplot[gray, forget plot] coordinates {(0.5,0) (78.5,0)};
    \addplot[gray, dashed, forget plot] coordinates {(0.5,2) (78.5,2)};
    \addplot[gray, dashed, forget plot] coordinates {(0.5,-3) (78.5,-3)};
    \addplot[only marks, mark=o, draw=plotblue, fill=white, line width=0.6pt, mark size=1.5pt, forget plot] coordinates {(1,-0) (4,0.0058527262) (7,-0.0026471476) (10,-0.0029659665) (13,-0)};
    \addplot[only marks, mark=square, draw=plotblue, fill=white, line width=0.6pt, mark size=1.5pt, forget plot] coordinates {(2,-0) (5,-0) (8,-0.00328857) (11,-0.00024566965) (14,-0.00011721128)};
    \addplot[only marks, mark=triangle, draw=plotblue, fill=white, line width=0.6pt, mark size=1.5pt, forget plot] coordinates {(3,-0) (6,-0) (9,-0.0032870715)};
    \addplot[only marks, mark=x, draw=plotblue, line width=0.9pt, mark size=1.5pt, forget plot] coordinates {(12,0) (15,0)};
    \addplot[only marks, mark=o, draw=plotteal, fill=white, line width=0.6pt, mark size=1.5pt, forget plot] coordinates {(16,-0)};
    \addplot[only marks, mark=square, draw=plotteal, fill=white, line width=0.6pt, mark size=1.5pt, forget plot] coordinates {(17,-0)};
    \addplot[only marks, mark=triangle, draw=plotteal, fill=white, line width=0.6pt, mark size=1.5pt, forget plot] coordinates {(18,-0)};
    \addplot[only marks, mark=o, draw=plotgreen, fill=white, line width=0.6pt, mark size=1.5pt, forget plot] coordinates {(19,-0)};
    \addplot[only marks, mark=square, draw=plotgreen, fill=white, line width=0.6pt, mark size=1.5pt, forget plot] coordinates {(20,-0)};
    \addplot[only marks, mark=triangle, draw=plotgreen, fill=white, line width=0.6pt, mark size=1.5pt, forget plot] coordinates {(21,-0)};
    \addplot[only marks, mark=o, draw=plotbrown, fill=white, line width=0.6pt, mark size=1.5pt, forget plot] coordinates {(22,-0) (25,-0)};
    \addplot[only marks, mark=square, draw=plotbrown, fill=white, line width=0.6pt, mark size=1.5pt, forget plot] coordinates {(23,-0) (26,-0)};
    \addplot[only marks, mark=triangle, draw=plotbrown, fill=white, line width=0.6pt, mark size=1.5pt, forget plot] coordinates {(24,-0) (27,-0)};
    \addplot[only marks, mark=o, draw=plotpurple, fill=white, line width=0.6pt, mark size=1.5pt, forget plot] coordinates {(28,-0)};
    \addplot[only marks, mark=square, draw=plotpurple, fill=white, line width=0.6pt, mark size=1.5pt, forget plot] coordinates {(29,-0)};
    \addplot[only marks, mark=triangle, draw=plotpurple, fill=white, line width=0.6pt, mark size=1.5pt, forget plot] coordinates {(30,-0)};
    \addplot[only marks, mark=o, draw=plotorange, fill=white, line width=0.6pt, mark size=1.5pt, forget plot] coordinates {(31,-0) (34,-0) (37,-0) (40,-0) (43,-1.3734584)};
    \addplot[only marks, mark=square, draw=plotorange, fill=white, line width=0.6pt, mark size=1.5pt, forget plot] coordinates {(32,-0) (35,-0.32192809) (38,-0) (41,-0) (44,-1.3061031)};
    \addplot[only marks, mark=triangle, draw=plotorange, fill=white, line width=0.6pt, mark size=1.5pt, forget plot] coordinates {(33,-0) (36,-0.32192809) (39,-0) (42,-0) (45,-1.5231232)};
    \addplot[only marks, mark=o, draw=plotred, fill=white, line width=0.6pt, mark size=1.5pt, forget plot] coordinates {(46,-0) (49,-0) (52,-0.46821754) (55,-0.0022881766) (58,-0.0073233408)};
    \addplot[only marks, mark=square, draw=plotred, fill=white, line width=0.6pt, mark size=1.5pt, forget plot] coordinates {(47,-0) (50,-0.011495639) (53,-0.41232311) (56,-0.0022630515) (59,-0.010753056)};
    \addplot[only marks, mark=triangle, draw=plotred, fill=white, line width=0.6pt, mark size=1.5pt, forget plot] coordinates {(48,-0) (51,-0) (54,-0.41769685) (57,-0.10674316) (60,-0.010354315)};
    \addplot[only marks, mark=o, draw=plotyellow, fill=white, line width=0.6pt, mark size=1.5pt, forget plot] coordinates {(61,-0) (64,-0.37196878) (67,-0.27968565) (70,-0.034419805) (73,-0.37706965)};
    \addplot[only marks, mark=square, draw=plotyellow, fill=white, line width=0.6pt, mark size=1.5pt, forget plot] coordinates {(62,-0) (65,-0.36678233) (68,-0.34203567) (71,-0.054842071) (74,-0.39756253)};
    \addplot[only marks, mark=triangle, draw=plotyellow, fill=white, line width=0.6pt, mark size=1.5pt, forget plot] coordinates {(63,-0) (66,-0.36678233) (69,-0.34203567) (72,-0.054842071) (75,-0.39756253)};
    \addplot[only marks, mark=o, draw=plotpink, fill=white, line width=0.6pt, mark size=1.5pt, forget plot] coordinates {(76,-0)};
    \addplot[only marks, mark=square, draw=plotpink, fill=white, line width=0.6pt, mark size=1.5pt, forget plot] coordinates {(77,-0)};
    \addplot[only marks, mark=triangle, draw=plotpink, fill=white, line width=0.6pt, mark size=1.5pt, forget plot] coordinates {(78,-0)};
    \node[text=gray, font=\tiny, inner sep=0.5pt, anchor=north west, yshift=-0.5pt] at (axis cs:2.84,2) {\textsc{Anytime} \textsc{Default} better};
    \node[text=gray, font=\tiny, inner sep=0.5pt, anchor=south west, yshift=0.5pt] at (axis cs:2.84,-3) {\textsc{Anytime} \textsc{Virtual-Best} better};
    \end{axis}
    \end{tikzpicture}
    \caption{\mbox{\textsc{Anytime}: \textsc{Default} vs. \textsc{Virtual-Best} (15min)}}
    \label{fig:progress-anytime-all-vs-anytime-best-15min}
  \end{subfigure}%
  \par\vspace{-0.5ex}
  \caption{Cause size upper bound ratios after 60 seconds (left) and 15 minutes (right).}
  \label{fig:progress-anytime-only}
\end{figure*}
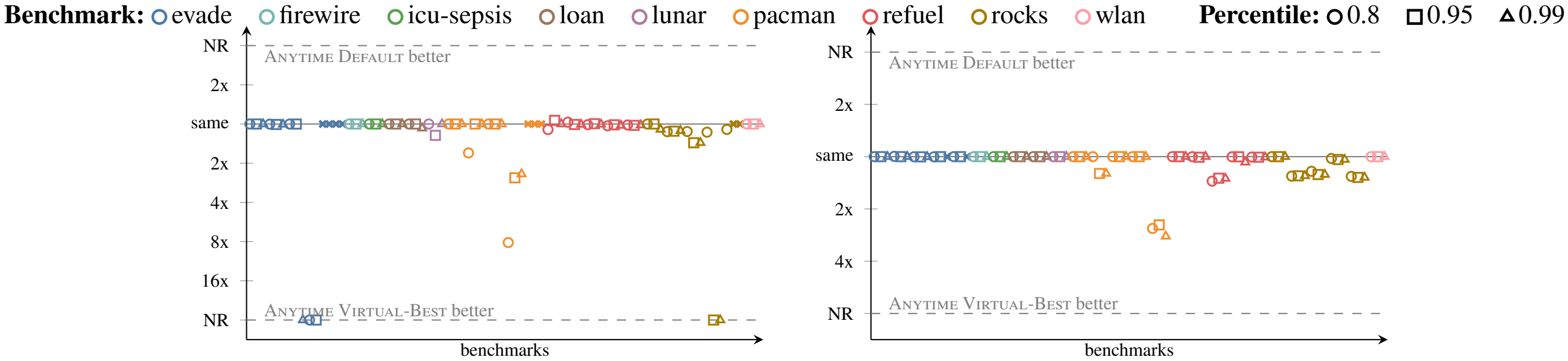

\subsection{QuickXPlain Algorithm}

A variant of QuickXPlain instantiated on policy causes is shown in \cref{alg:quickxplain}.
QuickXPlain finds a minimal subset of a candidate set preserving a monotone property by recursively splitting the candidates in half: if one half alone already satisfies the property, the other half is discarded outright; otherwise the algorithm recurses on both halves, fixing whichever half was just excluded as background. Here the candidates are the state-action pairs of \(\pi\), and the property is \(\mathrm{Sat}(\chi) :\equiv \forall \pi' \supseteq \chi.\ \M[\pi'] \vDash \varphi\) (i.e., condition \SCa{}), which is monotone since fixing more decisions only removes completions of \(\chi\) and so cannot reintroduce a violation.

An intuitive explanation of the QuickXPlain algorithm is given in \cite{DBLP:journals/air/Rodler22}.

\subsection{Anytime Configurations}
\label{app:anytimeconfigs}
The anytime algorithm's QuickXPlain-based minimizer (\cref{sec:xplain}) can be run under any of several preference orders: (1) occupation measure under $\pi$, (2) the difference between $\pi$'s value at a state and the worst case, (3) the product of (1) and (2), (4) a breadth-first order, or (5) random.
We compare two ways of using these orders.
\textsc{Anytime}, the default configuration used throughout the main text, runs all preference-order minimizers concurrently, sharing the same resource budget, and reports the best cause found across all of them.
\textsc{Anytime Virtual-Best} instead runs each preference order as a separate, independent run under the same budget, and reports the best result among these separate runs for each instance.
Virtual-Best is therefore not itself a deployable algorithm: it uses an unrealistic, in-hindsight-optimal preference order per instance, and so serves only as an oracle upper bound measuring how much is lost by running all minimizers together on a shared budget.
\Cref{fig:progress-anytime-all-vs-anytime-best-60s,fig:progress-anytime-all-vs-anytime-best-15min} compare the two: on some models, focusing on a particular preference order outperforms the combined default, but running all minimizers concurrently often matches the best minimizer selected in hindsight, confirming that the default is reasonable, though not optimal for every individual benchmark.

\subsection{Proofs}
We first clarify the statement of \cref{thm:samplepolicies}.

We (asymptotically) uniformly sample random MDP policies using Markov chain Monte carlo (MCMC). For this, we define a Markov chain on the space of full policies (as before).
\begin{definition}[MCMC Transition Procedure]
    \label{def:mcmctrans2}
    Given a satisfying policy \(\pi\), we transition to a new policy \(\pi'\) as follows:
    \begin{enumerate}
        \item Draw a state \(s \sim \mathrm{Unif}(S)\).
        \item Draw an action \(\alpha \sim  \mathrm{Unif}(\Act(s))\).
        \item Define \(\pi'\) such that \(\pi'(s)=\alpha\) and \(\pi'(s') = \pi(s')\) for all \(s' \in S \setminus \{s\}\).
        \item If \(\M[\pi'] \not\vDash \varphi\), go to 2 (keeping the same \(s\)).
        \item Step to \(\pi'\).
    \end{enumerate}
\end{definition}
This is a \emph{random-scan Gibbs sampler} \cite{roberts2004general}. This procedure yields an MC that has a uniform stationary distribution.

\begin{theorem}
    \label{thm:converge}
    The MC \(\mathcal{D}\) induced by the transition relation in \cref{def:mcmctrans} converges in total variation to the uniform distribution over satisfying policies. That is, \[\lim_{n \rightarrow \infty} ||\P_{\mathcal{D}}^n(\pi, \cdot) - \mathrm{Unif}(\Pi)|| = 0.\]
\end{theorem}
This theorem appears in \citep{samplingpolicies}, we provide the proof here.
We can thus sample satisfying policies uniformly at random using MCMC and \cref{def:mcmctrans}. This involves starting at any satisfying policy generated, e.g., by policy iteration, running  \cref{def:mcmctrans} for a sufficient amount of time, and returning the output.
Towards proving \cref{thm:converge}, we have to establish properties about the MC induced by \cref{def:mcmctrans}.
We first define \emph{neighbor policies} and find a closed form of this MC.

\begin{definition}[Neighbor policy]
    We say that a satisfying policy \(\pi\) is an \emph{\(s\)-neighbor} of a satisfying policy \(\pi'\) if there exists a state \(s \in S\) with \(\pi(s) \neq \pi'(s)\), and for all states \(s \neq s' \in S\) we have \(\pi(s') = \pi'(s')\).
    We write \(\Neigh(\pi, s)\) as the set of all \(s\)-neighbors of \(\pi\), and \(\Neigh(\pi) \coloneq \bigcup_{s \in S} \Neigh(\pi, s)\).
\end{definition}

We remark that being \(s\)-neighbors is symmetric. We claim that the transition procedure in \cref{def:mcmctrans} yields the following Markov chain:
\begin{definition}[policy MC]
\label{def:schedmc}
The policy MC
\(\D = (S_\D, \P_\D)\) is the finite Markov chain with
\(S_\D = \{\pi \mid \M[\pi] \vDash \varphi\}\) and \(\P_\D\) defined as follows:
\begin{align*}
    \P_\D(\pi, \pi') &= \frac{1}{|S| \cdot \big(|\Neigh(\pi, s)| + 1\big)}  \text{ if } \pi' \in \Neigh(\pi,s),\\
    \P_\D(\pi, \pi') &= \sum_{s \in S} \frac{1}{|S| \cdot \big(|\Neigh(\pi, s)| + 1\big)} \text{ if \(\pi'\) = \(\pi\)}, \\
    \P_\D(\pi, \pi') &= 0 \text{ otherwise.}
\end{align*}
\end{definition}

\begin{theorem}
    The procedure in \cref{def:mcmctrans} samples exactly from \(\P_\D(\pi, \cdot)\) (\cref{def:schedmc}).
\end{theorem}

\begin{proof}
    We show that the probability that \cref{def:mcmctrans} yields \(\pi'\) given \(\pi\), written \(\P'_\D(\pi, \pi')\), is equal to \(\P_\D(\pi, \pi')\).
    \emph{Case 1:} \(\pi'\) is an \(s\)-neighbor of \(\pi\). Note that \(\pi'\) thus cannot be an \(s'\)-neighbor of \(\pi\) for any \(s' \neq s\). In line 1, the probability to pick state \(s\) is \({|S|}^{-1}\). Lines 2--4 use rejection sampling to sample uniformly at random from \(\Neigh(\pi, s) \cup \{\pi\}\), and as \(\pi \notin \Neigh(\pi, s)\), the probability to return the action \(\pi'(s)\) is \((|\Neigh(\pi, s)| + 1)^{-1}\). Thus, we have \[
        \P'_\D(\pi, \pi') = \frac{1}{|S| \cdot \big(|\Neigh(\pi, s)| + 1\big)} = \P_\D(\pi, \pi')
    \]

    \emph{Case 2:} \(\pi' = \pi\). In line 1, the probability to pick any state \(s\) is \({|S|}^{-1}\). As shown above, the probability that rejection sampling returns the action \(\pi(s)\) is \((|\Neigh(\pi, s)| + 1)^{-1}\). In total, the probability to pick \(\pi\) is\[
        \P'_\D(\pi, \pi) = \sum_{s \in S}  \frac{1}{|S| \cdot \big(|\Neigh(\pi, s)| + 1\big)} = \P_\D(\pi, \pi)
    \]

    \emph{Case 3:} Suppose \(\pi' \neq \pi\) and \(\pi' \notin \Neigh(\pi)\). Then, the procedure will never return \(\pi'\). Thus, \(\P'_\D(\pi, \pi') = 0 = \P_\D(\pi, \pi')\).
\end{proof}
Next, we show a property about neighbors that will help us to show irreducibility of the MC. Intuitively, we show that can reach any policy \(\pi'\) from any given policy \(\pi\) while only changing actions one-by-one (i.e., walking over neighbors) and while keeping the property satisfied. The challenge is that one needs to take care of the order in which to change actions, as not all paths over neighbors from \(\pi\) to \(\pi'\) keep the property satisfied at all times.

\begin{lemma}
\label{lemma:connected}
For any two satisfying policies \(\pi\) and \(\pi'\),
there exist satisfying policies \(\pi_1, \ldots, \pi_n\) s.t.\ \(\pi = \pi_1\),
\(\pi' = \pi_n\), and \(\pi_i \in \Neigh(\pi_{i+1})\) for all
\(i \in \{1, \ldots, n-1\}\).
\end{lemma}

\emph{Proof.}
Without loss of generality, assume \(V^{\pi}(s_0) \geq V^{\pi'}(s_0)\). Let \(X = \{s \mid \pi(s) \neq \pi'(s)\}\). If \(X\) is empty, then \(\pi = \pi'\) and we are done. Suppose \(X\) is nonempty.
It suffices to find a state \(s \in X\) such that the policy \(\pi_s\), which agrees with \(\pi'\) on \(S\setminus\{s\}\) and sets \(\pi_s(s)=\pi(s)\), is satisfying. The rest follows by complete induction: As \(\pi_s\) is then a neighbor of \(\pi'\), and \(|\{t:\pi_s(t)\neq\pi(t)\}|=|X|-1\), the inductive hypothesis gives a path over neighbors from \(\pi\) to \(\pi_s\).

We first pick this \(s \in S\).
For this, apply the performance difference lemma given \(\pi'\) and \(\pi\):
\[V^{\pi}(s_0) - V^{\pi'}(s_0) = \sum_{s \in S} d^{\pi}(s)\bigl(Q^{\pi'}(s, \pi(s)) - V^{\pi'}(s)\bigr) \geq 0,\]
where \(d^{\pi}(s) \geq 0\) is the expected number of visits to \(s\)
under \(\pi\) before reaching \(T\), and
\(Q^{\pi'}(s, a) = \sum_{s'} P(s, a, s') V^{\pi'}(s')\). For
\(s \notin X\), we have \(\pi(s) = \pi'(s)\), so
\(Q^{\pi'}(s, \pi(s)) = V^{\pi'}(s)\) by the Bellman equation, making
that term zero. Thus:
\begin{align*}
&V^{\pi}(s_0) - V^{\pi'}(s_0)  \\
=&\sum_{s \in X} d^{\pi}(s)\bigl(Q^{\pi'}(s, \pi(s)) - V^{\pi'}(s)\bigr) \tag{$\star$} \label{stareq} \\
\geq& 0.
\end{align*}

\emph{Case 1:}
Suppose that \(d^\pi(s) = 0\) for all \(s \in X\). Then, all states \(s \in X\) are unreachable under \(\pi\), and as \(\pi'\) only differs at those states, all states \(s \in X\) are also unreachable under \(\pi'\) and \(\pi_s\). Thus, all policies \(\{\pi, \pi', \pi_s\}\) have the same value at \(s_0\) and \(\M[\pi_s] \vDash \varphi\) for any \(s \in S\).

\emph{Case 2:}
Suppose that \(d^\pi(s) > 0\) for some \(s \in X\).
It cannot be the case that
\[
Q^{\pi'}(s,\pi(s)) - V^{\pi'}(s) < 0
\]
for every state $s \in X$ with $d^\pi(s)>0$, since then, \cref{stareq} would be strictly negative. Thus, pick an $s$ with $Q^{\pi'}(s,\pi(s)) \geq V^{\pi'}(s)$.

For every state $t\neq s$, we have $\pi_s(t)=\pi'(t)$, and therefore
\[
Q^{\pi'}(t,\pi_s(t)) = Q^{\pi'}(t,\pi'(t)) = V^{\pi'}(t)
\]
by the Bellman equation for $\pi'$. At the state $s$, we have
\[
Q^{\pi'}(s,\pi_s(s)) = Q^{\pi'}(s,\pi(s)) \ge V^{\pi'}(s).
\]
Thus,
\[
Q^{\pi'}(t,\pi_s(t)) \ge V^{\pi'}(t)
\qquad\text{for all }t\in S.
\]
By the policy improvement theorem, it follows that
\[
V^{\pi_s}(t) \ge V^{\pi'}(t)
\qquad\text{for all }t\in S.
\]
In particular,
\[
V^{\pi_s}(s_0) \ge V^{\pi'}(s_0) \ge \nu,
\]
so $\M[\pi_s] \vDash \varphi$.

\begin{theorem}
    \label{thm:dprops}
    \(\D\) is reversible, irreducible, and aperiodic.
\end{theorem}

\begin{proof}
\begin{description}
    \item[Reversible:] 
    For each pair of policies \(\pi, \pi'\) we will show \(\P_\D(\pi, \pi') = \P_\D(\pi', \pi)\). We have three cases. (1): Suppose that \(\pi = \pi'\). Then the statement is trivially true.
    (2) Suppose that \(\pi' \neq \pi\) and \(\pi \notin \Neigh(\pi)\). Then \(\P_\D(\pi, \pi') = 0 = \P_\D(\pi', \pi)\).
    (3) Suppose that \(\pi' \in \Neigh(\pi)\). We have to show:
    \begin{align*}
    \P_\D(\pi, \pi')
    &= \frac{1}{|S| \cdot \big(|\Neigh(\pi, s)| + 1\big)} \\
    &\overset{!}{=} \frac{1}{|S| \cdot \big(|\Neigh(\pi', s)| + 1\big)}
    = \P_\D(\pi', \pi).
    \end{align*}
    Indeed, \(\Neigh(\pi, s)\) and \(\Neigh(\pi', s)\) contain the same number of policies: the number of satisfying policies \(\pi''\) that agree with \(\pi\) (resp. \(\pi'\)) on all states \(s' \neq s\) is the same.
    \item[Irreducible:] This is a direct corollary of \cref{lemma:connected} combined with the fact that \(\D\) always has nonzero transitions between \(s\)-neighbors.
    \item[Aperiodicity:] As each state in \(\D\) has a nonzero self-loop, \(\D\) is aperiodic.
\end{description}
\end{proof}

We can now prove \cref{thm:converge}.

\begin{proof}[Proof of \cref{thm:converge}]
    Invoke \cref{thm:dprops}. As \(\D\) is reversible, \(\D\) has a uniform stationary distribution. As \(\D\) is additionally irreducible and aperiodic, it follows from \cite[Theorem 4]{roberts2004general} that for all satisfying \(\pi\), we have \(\lim_{n \rightarrow \infty} ||\P^n(\pi, \cdot) - \mathrm{Unif}(\Pi)|| = 0\).
\end{proof}

\begin{proof}[Proof of \cref{thm:findcause}]
    This follows from the fact that \SCa{} is monotonic w.r.t. \(\subseteq\), and the correctness proof of QuickXPlain provided in \citep{DBLP:journals/air/Rodler22}.
\end{proof}

\section{Case Study Details}\label{app:case_descriptions}

\subsection{Lunar Lander}
\label{app:LunarLanderDetails}

This case is based on the Lunar Lander environment from {\sf \small OpenAI Gym}~\cite{openaigym}, previously used by~\citep{DBLP:conf/vmcai/RafieioskoueiRB26} to investigate critical states under a fixed policy; here, we instead consider the underlying MDP.

\emph{The model.}
The system models a capsule during its final approach to a landing pad, where at each step the controller selects \texttt{noop}, \texttt{left engine}, \texttt{right engine}, or \texttt{main engine}, determining which thrusters fire.

\emph{Method}
We construct an MDP with 9433 states by training multiple controllers in the environment, and sample their actions in each state to construct $Act(s)$, and introduce stochastic noise in successor states simulating real-world environments and sensor inaccuracy.
It is important to note that while the simulation is not discrete, we approach the case from the perspective of examining logs of the lander rather than an MDP representing the simulation itself.
In this sense, the model should also be viewed as an expert system as only actions observed in the learned controllers are permissible.

\subsection{ICU-Sepsis}
\label{app:icusepsisdetails}
The ICU-Sepsis Benchmark from Choudhary et al.~\cite{DBLP:conf/rlc/ChoudharyGT24}, where data collected from sepsis patients in the ICU and their treatment actions are used to construct an MDP.

\emph{The model}
In this case our goal is find a policy cause which guarantees a survival rate according to a threshold. The authors of this benchmark report a survival rate of 0.78 for the expert policy they obtained. 
The model consists of 716 states, and we augment the model with two sink states representing $\varphi$ and $\neg\varphi$ to assist with labeling for our solver. 
The model has a total of 476 non-trivial choices. 
In this model, both the expert policy and a random policy achieve a survival rate of 0.78 for patients according to Choudhary et al. and 0.88 with an optimal policy.

\emph{Method}
We omit the details of the model's construction and refer the reader to ~\cite{DBLP:conf/rlc/ChoudharyGT24} for further details.

\begin{figure}[t]
    \label{fig:icu-sepsis}
    \centering
        \centering
        \includegraphics[width=\linewidth]{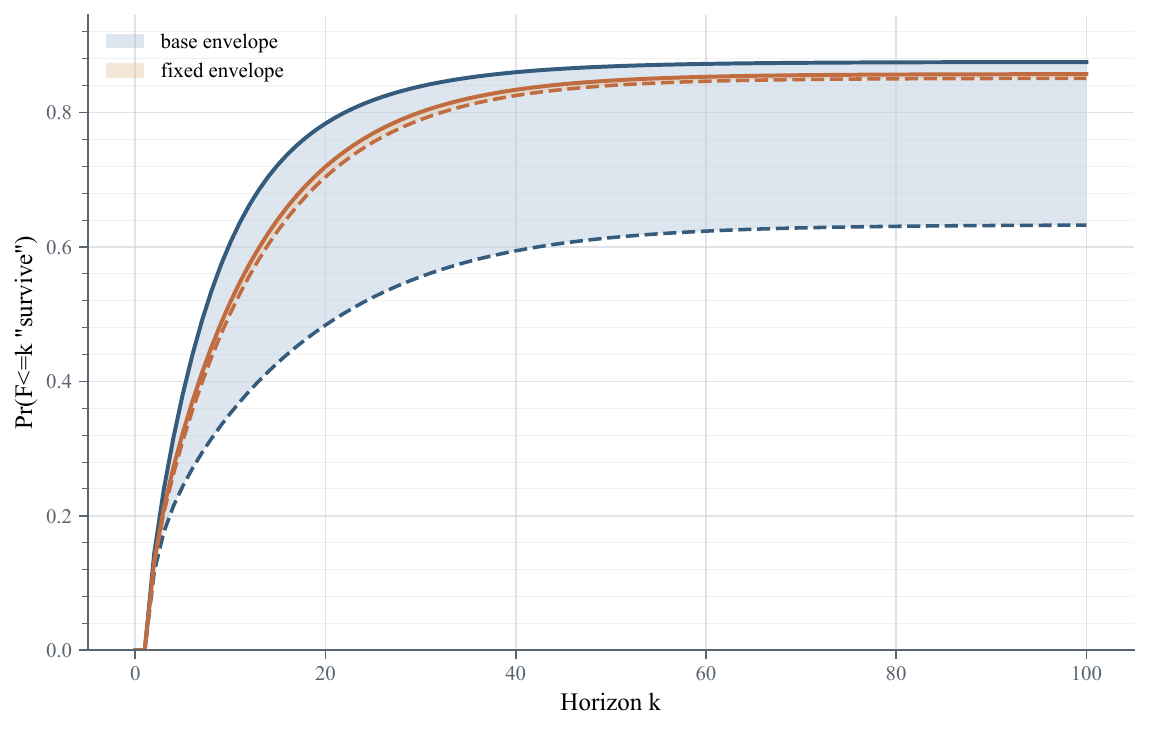}

    \caption{Reachability probability ranges for the ICU-Sepsis model within time horizon~$k$. Horizon is chosen arbitrarily for illustrative purposes. The blue region shows
    the probability range between $P_{\min}$ and $P_{\max}$. The
    smaller orange region shows the probability range after applying a
    partial policy satisfying $\varphi$.}
\end{figure}

\section{Cause sizes}
\label{app:causesizes}

In this section we report our observations on different characteristics of our models that may affect the size of policy causes relative to the size of the model and their growth as thresholds become more strict.

\emph{Expert policies}
The ICU-Sepsis case study is generated from patient data from a hospital setting which greatly limits the actions that are likely to be observed in the data set.
As a consequence of medical experts making the treatment decisions, any clearly inappropriate actions are not expected to be observed in the data.
This detail greatly raises the probability of a good outcome for a patient over a model with all possible treatments, but also generally prevents the existence of any critical choices which a bad action choice would greatly reduce the patient's chance of survival over the other actions.
Additionally, the model employs an observation threshold $\tau$ that omits actions observed fewer times for each state in the dataset, eliminating any uncommonly chosen actions in the data.

\emph{Initial state structure}
Another characteristic in a model which we found to impact minimum cause size is how the initial state is structured in the dataset.
For example, the lunar lander case study contains one initial state from which all traces begin.
On the other hand, the ICU-Sepsis has a large number of possible starting states for a patient trajectory from the initial state, as not all patients have the same measurements and demographics when admitted to the hospital, and policies would need to account for choices in many of these different starting states.

\section{Benchmarks and Upper Bounds}
\label{app:benchmarks}

We show the models considered in Q2 and Q3 in \cref{tab:benchmarks}.

\begin{table*}
\centering
\begin{tabular}{lrrrrr}
\toprule
Case & $|S|$ & Non-trivial actions & $p=0.8$ & $p=0.95$ & $p=0.99$ \\
\midrule
bpic12\(^\star\) & 129 & 79 & \textbf{3} & \textbf{3} & \textbf{3} \\
bpic17\(^\star\) & 158 & 40 & \textbf{7} & \textbf{8} & \textbf{13} \\
evade-N03\(^\star\) & 205 & 384 & 23 & 23 & 23 \\
evade-N07 & 8,149 & 16,128 & 492 & 496 & 498 \\
evade-N11 & 53,021 & 105,600 & 2,178 & 2,191 & 2,192 \\
evade-N15 & 188,581 & 376,320 & 5,831 & 5,872 & -- \\
evade-N19 & 493,165 & 984,960 & 12,244 & 12,308 & -- \\
firewire\(^\star\) & 17,190 & 11,844 & \textbf{4} & \textbf{6} & 9 \\
icu-sepsis\(^\star\) & 717 & 1,525 & 322 & 418 & 454 \\
lunar\(^\star\) & 12,233 & 1,529 & \textbf{6} & \textbf{7} & \textbf{9} \\
pacman-N08 & 2,006 & 397 & \textbf{2} & \textbf{2} & \textbf{2} \\
pacman-N10 & 6,854 & 1,630 & \textbf{3} & \textbf{4} & \textbf{4} \\
pacman-N14 & 54,477 & 13,635 & \textbf{6} & \textbf{8} & \textbf{8} \\
pacman-N18\(^\star\) & 406,452 & 106,246 & \textbf{9} & \textbf{11} & \textbf{11} \\
pacman-N24 & 2,911,896 & 763,917 & 20 & 28 & 44 \\
refuel-N10\(^\star\) & 356 & 664 & 29 & 30 & 30 \\
refuel-N20 & 2,650 & 6,359 & 116 & 125 & 128 \\
refuel-N30 & 8,858 & 22,974 & 253 & 197 & 271 \\
refuel-N40 & 20,506 & 55,179 & 630 & 637 & 599 \\
refuel-N50 & 39,760 & 109,434 & 680 & 802 & 717 \\
rocks-N03\(^\star\) & 912 & 6,310 & \textbf{14} & \textbf{16} & \textbf{16} \\
rocks-N07 & 5,515 & 44,115 & 51 & 66 & 72 \\
rocks-N11 & 14,123 & 115,515 & 201 & 228 & 228 \\
rocks-N15 & 26,731 & 220,515 & 497 & 542 & 542 \\
rocks-N19 & 43,339 & 359,115 & 616 & 706 & 706 \\
wlan\(^\star\) & 8,625 & 2,731 & \textbf{3} & \textbf{3} & \textbf{5} \\
\bottomrule
\end{tabular}
\caption{Benchmarks and found upper bounds for \(p \in \{0.8, 0.95, 0.99\}\) in Q3. Bold number means that the bound is globally optimal. Star means that this benchmark is used in Q2.}
\label{tab:benchmarks}
\end{table*}

\end{document}